%% file: main.tex
\documentclass{article}
\usepackage[T1]{fontenc}
\usepackage{hyperref}

\usepackage[preprint]{icml2027}
\hypersetup{pdfsubject={Preprint}}
\makeatletter
\ifdefined\pdfrunninglinkoff
  \let\treestack@orig@head\f@nch@head
  \renewcommand\f@nch@head[6]{\pdfrunninglinkoff\treestack@orig@head{#1}{#2}{#3}{#4}{#5}{#6}\pdfrunninglinkon}
  \let\treestack@orig@foot\f@nch@foot
  \renewcommand\f@nch@foot[6]{\pdfrunninglinkoff\treestack@orig@foot{#1}{#2}{#3}{#4}{#5}{#6}\pdfrunninglinkon}
  \let\treestack@orig@psplain\ps@plain
  \renewcommand\ps@plain{\treestack@orig@psplain
    \let\treestack@plain@oddfoot\@oddfoot
    \def\@oddfoot{\pdfrunninglinkoff\treestack@plain@oddfoot\pdfrunninglinkon}%
    \let\treestack@plain@evenfoot\@evenfoot
    \def\@evenfoot{\pdfrunninglinkoff\treestack@plain@evenfoot\pdfrunninglinkon}}
\fi
\makeatother
\newcommand{\RETURN}{\textbf{return}\ }
\usepackage{amsmath,amssymb,amsthm,mathtools}
\usepackage{booktabs,placeins}
\usepackage{longtable}
\usepackage{multirow}
\usepackage{graphicx}
\usepackage{subcaption}
\usepackage{tikz}
\usetikzlibrary{arrows.meta,positioning,calc,fit}
\usepackage{tabularx}
\usepackage{microtype}
\renewcommand{\topfraction}{0.9}

\renewcommand{\textfraction}{0.1}
\newtheorem{theorem}{Theorem}

\newtheorem{proposition}{Proposition}

\theoremstyle{remark}

\newcommand{\TreeStack}{\textsc{TreeStack}}
\newcommand{\LexTopK}{\textsc{LexTopK}}
\newcommand{\ErshovLast}{\textsc{Ershov-Last}}
\newcommand{\E}{\mathbb{E}}

\icmltitlerunning{TreeStack: Bounded-State Tree Verification for Language Models with Recurrent Layers}
\begin{document}
\twocolumn[
\icmltitle{TreeStack: Bounded-State Tree Verification for Language Models with Recurrent Layers}
\begin{icmlauthorlist}
\icmlauthor{Ziyu Fei}{xhs}
\icmlauthor{Zhan Su}{xhs}
\icmlauthor{Houhong Liang}{xhs}
\icmlauthor{Mingxiao Ma}{xhs}
\icmlauthor{Huayi Jin}{xhs}
\icmlauthor{Zhaokai Luo}{xhs}
\end{icmlauthorlist}
\icmlaffiliation{xhs}{Xiaohongshu Inc}
\icmlcorrespondingauthor{Ziyu Fei}{\mbox{feiziyu@xiaohongshu.com}}
\icmlcorrespondingauthor{Zhaokai Luo}{\mbox{luozhaokai@xiaohongshu.com}}
\icmlkeywords{Speculative Decoding, Linear Attention, State Space Models, LLM Serving}
\vskip 0.3in
]
\printAffiliationsAndNotice{}
\begin{abstract}
Tree-structured speculative decoding can improve token acceptance over linear chains by verifying branching continuations in one pass; however, in language models with recurrent layers, in-place state updates overwrite parent states needed by sibling branches, forcing snapshot-based verifiers to clone large per-node states across layers and starve KV and prefix caches. We present \TreeStack{}, an exact recurrent tree verifier that eliminates per-node state snapshots and supports deterministic cross-request budgeting. For single-pass verification under the single-working-state model, scheduling maximum-demand branches last (\ErshovLast{}) achieves the tight logarithmic minimum of live auxiliary state slots; \TreeStack{} shares this stack across all recurrent layers and pairs it with snapshot-free short convolution and fused cross-layer state commit. Under a shared batch budget, Target-Only verification makes expected token gains additive across nodes, and \LexTopK{} selects ancestor-closed subtrees deterministically in one GPU block without host synchronization. Implemented in SGLang across four hybrid models spanning Gated DeltaNet, Kimi Delta Attention, and Mamba-2 on code, math, and long-context tasks, \TreeStack{} cuts per-request recurrent verification memory by $28\times$--$70\times$, expands KV and prefix-cache capacity, consistently outperforms width-matched per-node snapshot verification across single-turn (up to $2.44\times$) and multi-turn serving (up to $2.92\times$ throughput), lifts sustained equal-budget throughput by up to $13.0\%$ over uniform allocation via \LexTopK{}, and accelerates single-request autoregressive decoding up to $6.30\times$.
\end{abstract}

\input{sections/01_intro}
\input{sections/02_related}
\input{sections/03_budgeting_and_lextopk}
\input{sections/04_stackgdn_kernels}

\input{sections/05_experiments}
\input{sections/06_conclusion}

\clearpage
\section*{Impact Statement}
This paper presents work whose goal is to advance the field of Machine Learning. There are many potential societal consequences of our work, none which we feel must be specifically highlighted here.
\setlength{\bibsep}{3.5pt plus 0.5pt}
\bibliographystyle{icml2027}
\renewcommand{\bibpreamble}{\clubpenalty=10000\widowpenalty=10000\interlinepenalty=10000}
\bibliography{references}

\newpage
\appendix
\onecolumn
\input{sections/appendix_proofs}

\end{document}

%% file: sections/01_intro.tex
\section{Introduction}
\label{sec:intro}

A linear draft chain commits its entire speculative budget to one continuation: once a draft token mismatches, every subsequent token is wasted. Tree-structured speculative decoding (via serial draft heads or one-shot parallel drafters) branches multiple continuations from shared prefixes so one target pass verifies an entire candidate tree.

\input{figures/fig1_architecture}
Verifying an $N$-node candidate tree (e.g., $8$--$16$ tokens) imposes sharply different memory costs on attention and recurrent layers. Full attention appends $N$ compact key--value (KV) vectors with a tree mask, whereas recurrent layers---including Gated DeltaNet (GDN)~\citep{yang2024gdn}, Kimi Delta Attention (KDA)~\citep{team2025_2510_26692}, and Mamba-2~\citep{dao2024mamba2}, in pure recurrent or hybrid models---update fixed-size state matrices in place. Along a linear chain~\citep{liou2026replayssm}, one working state advances in place and accepted tokens replay from the initial state; on a tree, evaluating one child overwrites the parent state needed by siblings. Per-node snapshots avoid write hazards but scale state memory with tree size and layer count, starving KV and prefix caches---causing startup out-of-memory (OOM) errors, limiting active batch size on long inputs, or forcing multi-turn cache evictions (e.g., $1.15\text{ GiB}$/req/GPU---$36.7\text{ GiB}$ per GPU at a capacity of $32$ requests---for 48 GDN layers on Qwen3.8-27B under 2-way tensor parallelism, $\mathrm{TP}{=}2, N{=}16$). Recomputing from the root wastes FLOPs, while parallel factorizations~\citep{wang2026twig,ghantasala2026treewy} alter reduction orders and risk token flips. We instead execute exact step-by-step updates at every node while scheduling traversal to bound live fork states.

Under concurrent serving, verifying every tree at full width scales verification tokens linearly with batch size and saturates compute, whereas uniformly shrinking trees truncates deep hits on high-confidence requests. Under Target-Only verification~\citep{svirschevski2024specexec,hu2026_2610_11750}, each retained non-root node contributes its target path probability to the expected batch output length, turning cross-request pruning into ancestor-closed top-$k$ forest selection.

Figure~\ref{fig:architecture} unites two orthogonal mechanisms in \TreeStack{}. \textbf{Bounded-state verification.} \TreeStack{} replaces per-node snapshots with \ErshovLast{} traversal (bounding live auxiliary slots to $\le\lfloor\log_2(W+1)\rfloor - 1$ without recomputation during verification); all recurrent layers share one stack (independent of $L_{\mathrm{rec}}$), while each layer stores compact 1D replay records, with ancestry-gather short convolution, in-kernel replay staging, and two-launch fused commit across GDN, KDA, and Mamba-2.

\noindent\textbf{Cross-request tree budgeting (\LexTopK{}).} Native trees run \ErshovLast{} directly; under a batch budget, a single-block packed-integer GPU sort maximizes retained scores without host synchronization, matching a frontier priority queue.

Across code, math, and long-context tasks with MTP~\citep{gloeckle2024mtp}, EAGLE-3~\citep{li2025eagle3}, DFlash, and DFlash-2~\citep{chen2026dflash,inco2026dflash2} on GDN, KDA, and Mamba-2, \TreeStack{} cuts recurrent verification memory by $28\times$--$70\times$, expands startup KV capacity to run minimum-GPU deployments where per-node snapshots fail with OOM, consistently outperforms width-matched per-node snapshot verification in single-turn (up to $2.44\times$) and multi-turn serving (up to $2.92\times$), lifts sustained equal-budget throughput by up to $13.0\%$ over uniform allocation, and accelerates single-request decoding up to $6.30\times$.

%% file: figures/fig1_architecture.tex
\begin{figure*}[t]
\centering
\newsavebox{\tsstepone}\newsavebox{\tssteptwo}\newsavebox{\tsstepthree}%
\sbox{\tsstepone}{\tikz[baseline=-0.55ex]\node[circle,fill=orange!80!black,text=white,inner sep=0.6pt,minimum size=7.4pt,font=\sffamily\tiny\bfseries]{1};}%
\sbox{\tssteptwo}{\tikz[baseline=-0.55ex]\node[circle,fill=orange!80!black,text=white,inner sep=0.6pt,minimum size=7.4pt,font=\sffamily\tiny\bfseries]{2};}%
\sbox{\tsstepthree}{\tikz[baseline=-0.55ex]\node[circle,fill=orange!80!black,text=white,inner sep=0.6pt,minimum size=7.4pt,font=\sffamily\tiny\bfseries]{3};}%
\resizebox{\textwidth}{!}{%
\begin{tikzpicture}[
  x=1cm, y=0.94cm,
  font=\sffamily\footnotesize,
  panel/.style={draw=black!28, dashed, rounded corners=4pt, fill=black!2, line width=0.55pt},
  ptitle/.style={font=\sffamily\scriptsize\bfseries, text=black!85, anchor=west},
  sublbl/.style={font=\sffamily\scriptsize, text=black!65, align=center},
  tnode/.style={circle, draw=blue!70!black, fill=blue!12, line width=0.7pt, minimum size=14.5pt, inner sep=0pt, font=\sffamily\scriptsize\bfseries, text=blue!75!black},
  pnode/.style={circle, draw=black!35, dashed, fill=black!4, line width=0.6pt, minimum size=14.5pt, inner sep=0pt, font=\sffamily\scriptsize, text=black!45},
  anode/.style={circle, draw=teal!75!black, fill=teal!18, line width=0.95pt, minimum size=14.5pt, inner sep=0pt, font=\sffamily\scriptsize\bfseries, text=teal!80!black},
  vnode/.style={circle, draw=blue!70!black, fill=blue!12, line width=0.75pt, minimum size=14.5pt, inner sep=0pt, font=\sffamily\scriptsize\bfseries, text=blue!75!black},
  gpubox/.style={draw=blue!55!black, fill=blue!6, rounded corners=3pt, line width=0.7pt},
  keepcell/.style={draw=blue!70!black, fill=blue!16, rounded corners=1.2pt, line width=0.6pt, minimum width=0.68cm, minimum height=0.48cm, inner sep=0.8pt, align=center, font=\sffamily\tiny\bfseries, text=blue!80!black},
  prunecell/.style={draw=black!35, dashed, fill=black!4, rounded corners=1.2pt, line width=0.55pt, minimum width=0.68cm, minimum height=0.48cm, inner sep=0.8pt, align=center, font=\sffamily\tiny, text=black!50},
  syncpill/.style={draw=teal!70!black, fill=teal!12, rounded corners=5.5pt, line width=0.55pt, inner xsep=3.5pt, inner ysep=1.2pt, font=\sffamily\tiny\bfseries, text=teal!80!black},
  regpill/.style={draw=blue!60!black, fill=blue!10, rounded corners=2pt, line width=0.55pt, inner xsep=3pt, inner ysep=1.5pt, font=\sffamily\tiny\bfseries, text=blue!75!black, align=left},
  stackslot/.style={draw=orange!75!black, fill=orange!15, rounded corners=1.8pt, line width=0.65pt, inner xsep=4pt, inner ysep=2.5pt, font=\sffamily\scriptsize, text=orange!60!black, align=left},
  replaybox/.style={draw=teal!75!black, fill=teal!12, rounded corners=2.5pt, line width=0.7pt, align=center, inner sep=2.8pt, font=\sffamily\scriptsize, text=teal!80!black},
  tedge/.style={draw=blue!65!black, line width=0.75pt},
  pedge/.style={draw=black!32, dashed, line width=0.6pt},
  aedge/.style={draw=teal!75!black, line width=1.15pt},
  flow/.style={-{Stealth[length=2.1mm,width=1.5mm]}, draw=black!75, line width=0.8pt},
  stackarr/.style={-{Stealth[length=1.8mm,width=1.3mm]}, draw=orange!75!black, line width=0.72pt},
  convarr/.style={-{Stealth[length=1.7mm,width=1.2mm]}, draw=purple!70!black, densely dotted, line width=0.75pt},
]

\draw[panel] (0,0) rectangle (8.35,4.90);
\node[ptitle] at (0.18,4.66) {Cross-Request Budgeting (\LexTopK{})};
\node[anchor=east, font=\sffamily\tiny\bfseries, text=blue!80!black] at (8.19,4.66) {Budget 8: 2 roots $+$ 6 non-root};

\draw[panel] (9.60,0) rectangle (20.30,4.90);
\node[ptitle] at (9.78,4.66) {Bounded-State Verification \& Fused Replay};

\node[sublbl, font=\sffamily\scriptsize\bfseries, text=black!75] at (2.15,4.30) {Request 1 (high confidence)};
\node[sublbl, font=\sffamily\scriptsize\bfseries, text=black!75] at (6.35,4.30) {Request 2 (low confidence)};

\node[tnode] (r1_0) at (2.15,3.88) {r};
\node[tnode] (r1_1) at (1.50,3.28) {.80};
\node[pnode] (r1_p) at (2.92,3.28) {.15};
\node[tnode] (r1_2) at (0.76,2.66) {.30};
\node[tnode] (r1_3) at (2.22,2.66) {.48};
\node[tnode] (r1_4) at (1.66,2.04) {.25};
\node[tnode] (r1_5) at (2.78,2.04) {.20};
\draw[tedge] (r1_0) -- (r1_1);
\draw[pedge] (r1_0) -- (r1_p);
\draw[tedge] (r1_1) -- (r1_2);
\draw[tedge] (r1_1) -- (r1_3);
\draw[tedge] (r1_3) -- (r1_4);
\draw[tedge] (r1_3) -- (r1_5);

\node[tnode] (r2_0) at (6.35,3.88) {r};
\node[tnode] (r2_1) at (5.60,3.26) {.35};
\node[pnode] (r2_2) at (7.10,3.26) {.12};
\node[pnode] (r2_3) at (5.14,2.62) {.14};
\node[pnode] (r2_4) at (6.06,2.62) {.10};
\node[pnode] (r2_5) at (7.44,2.62) {.08};
\draw[tedge] (r2_0) -- (r2_1);
\draw[pedge] (r2_0) -- (r2_2);
\draw[pedge] (r2_1) -- (r2_3);
\draw[pedge] (r2_1) -- (r2_4);
\draw[pedge] (r2_2) -- (r2_5);

\node[tnode, minimum size=8pt] (leg_r) at (3.62,1.76) {};
\node[anchor=west, font=\sffamily\scriptsize, text=black!75] at (3.80,1.76) {Retained};
\node[pnode, minimum size=8pt] (leg_p) at (5.38,1.76) {};
\node[anchor=west, font=\sffamily\scriptsize, text=black!65] at (5.56,1.76) {Pruned};

\draw[flow] (0.76,2.30) -- (0.76,1.52);
\draw[flow] (7.10,2.30) -- (7.10,1.52);

\draw[gpubox] (0.16,0.12) rectangle (8.19,1.52);
\node[anchor=west, font=\sffamily\tiny\bfseries, text=blue!80!black] at (0.26,1.35)
  {Single GPU Block (CUDA-Graph Kernel)};
\node[syncpill, anchor=east] at (8.09,1.35) {0 host sync (GPU-only)};

\node[keepcell] (k1) at (0.60,0.74) {.80\\[-1pt]\normalfont R1};
\node[keepcell] (k2) at (1.33,0.74) {.48\\[-1pt]\normalfont R1};
\node[keepcell] (k3) at (2.06,0.74) {.35\\[-1pt]\normalfont R2};
\node[keepcell] (k4) at (2.79,0.74) {.30\\[-1pt]\normalfont R1};
\node[keepcell] (k5) at (3.52,0.74) {.25\\[-1pt]\normalfont R1};
\node[keepcell] (k6) at (4.25,0.74) {.20\\[-1pt]\normalfont R1};

\draw[draw=red!75!black, dashed, line width=0.95pt] (4.98,0.42) -- (4.98,1.06);
\node[fill=red!8, draw=red!70!black, rounded corners=1.2pt, inner xsep=2pt, inner ysep=0.5pt,
      font=\sffamily\tiny\bfseries, text=red!75!black] at (4.98,1.11) {top-$k$};

\node[prunecell] (p1) at (5.68,0.74) {.15\\[-1pt]R1};
\node[prunecell] (p2) at (6.40,0.74) {.14\\[-1pt]R2};
\node[prunecell] (p3) at (7.12,0.74) {.12\\[-1pt]R2};
\node[font=\sffamily\scriptsize\bfseries, text=black!50] at (7.82,0.74) {$\dots$};

\node[font=\sffamily\tiny, text=black!70] at (4.18,0.26)
  {Sorted packed keys (path score $+$ tie-break ID)};

\draw[flow, line width=1.15pt] (8.35,1.62) -- node[above=2pt, align=center, font=\sffamily\scriptsize\bfseries, text=black!80] {Selected\\[-1pt]trees\\[-1pt]{\normalfont\tiny (Request 1)}} (9.60,1.62);

\node[sublbl, font=\sffamily\scriptsize\bfseries, text=black!75, anchor=west] at (9.78,4.30)
  {Phase 1: Ershov-Last Verify};
\node[regpill, anchor=west] at (9.78,3.84)
  {Working state in GPU registers\\[-1pt]\normalfont (in-place; no per-node snapshots)};

\node[anode] (a0) at (12.42,3.16) {0};
\node[anode] (a1) at (12.42,2.40) {1};
\node[vnode] (a2) at (11.34,1.60) {2};
\node[anode] (a3) at (13.42,1.60) {3};
\node[vnode] (a4) at (12.74,0.80) {4};
\node[anode] (a5) at (14.04,0.80) {5};

\draw[aedge] (a0) -- (a1);
\draw[tedge] (a1) -- (a2);
\draw[aedge] (a1) -- (a3);
\draw[tedge] (a3) -- (a4);
\draw[aedge] (a3) -- (a5);

\draw[flow, draw=teal!75!black, line width=0.7pt] (11.72,3.16) -- (a0.west);
\node[anchor=east, font=\sffamily\scriptsize, text=teal!75!black] at (11.70,3.16) {input $h_0$};
\node[anchor=north, font=\sffamily\scriptsize, text=black!65] at (11.34,1.28) {light leaf 2};
\node[anchor=north, font=\sffamily\scriptsize, text=teal!75!black] at (14.04,0.48) {accepted};

\draw[convarr] (a2.west) to[out=145,in=215,looseness=1.08] (a1.west);
\draw[convarr] (a1.west) to[out=145,in=215,looseness=1.08] (a0.west);
\node[font=\sffamily\tiny, text=purple!75!black, align=center] at (10.42,2.38)
  {Ancestry-gather\\short conv\\(no per-node\\conv history)};

\node[sublbl, font=\sffamily\scriptsize\bfseries, text=orange!65!black] at (17.56,4.34)
  {Shared Cross-Layer Stack (Forks Only)};
\node[stackslot, minimum width=4.68cm] (s1) at (17.56,3.48)
  {\textbf{Slot 1 --- 1 slot suffices:}\\[1.5pt]
   \usebox{\tsstepone}\;Push $h_1$, visit light 2\\[1pt]
   \usebox{\tssteptwo}\;Pop $h_1$ to 3 \textnormal{[slot free]}\\[1pt]
   \usebox{\tsstepthree}\;Reuse: push $h_3$, visit 4, pop to 5};
\node[stackslot, minimum width=4.68cm, minimum height=0.36cm, fill=orange!6, dashed, align=center] (s3) at (17.56,2.38)
  {$\dots$ up to $\lfloor\log_2(W\!+\!1)\rfloor\!-\!1$ slots};
\node[sublbl, font=\sffamily\tiny, text=black!65] at (17.56,2.00)
  {Shared \& reused across all recurrent layers $1\dots L_{\mathrm{rec}}$};

\draw[stackarr] (a1.north east) to[out=32,in=176]
  node[above, sloped, font=\sffamily\tiny\bfseries, text=orange!75!black, pos=0.48] {\usebox{\tsstepone}\,push $h_1$} (s1.west);
\draw[stackarr, dashed] (s1.south west) to[out=218,in=18]
  node[above=1.2pt, sloped, font=\sffamily\tiny\bfseries, text=orange!75!black, pos=0.56] {\usebox{\tssteptwo}\,pop $h_1$ / \usebox{\tsstepthree}\,reuse} (a3.north east);

\node[replaybox, minimum width=4.68cm] (replay) at (17.56,0.84)
  {\textbf{Phase 2: Fused Cross-Layer Replay}\\
   Replay $(0,1,3,5)$ (all $L_{\mathrm{rec}}$ layers)\\
   Update persistent state $h_0\!\to\!h'$ (exact)};

\draw[flow, draw=teal!75!black, line width=0.95pt] (a5.east) -- (replay.west);

\end{tikzpicture}%
}
\caption{\textbf{Overview of \TreeStack{}.} \textbf{Left:} Under budget $8$ ($2$ roots $+$ $6$ non-root nodes), \LexTopK{} ranks candidates across requests in one GPU block without host sync. \textbf{Right:} Expanding Request~1 (topological IDs $0$--$5$ from input $h_0$), each layer updates its working state in registers, gathers short-conv inputs from ancestors (no per-node conv history), saves fork states in a shared stack, and replays the accepted path $(0,1,3,5)$ from $h_0$ to obtain $h'$.}
\label{fig:architecture}
\end{figure*}
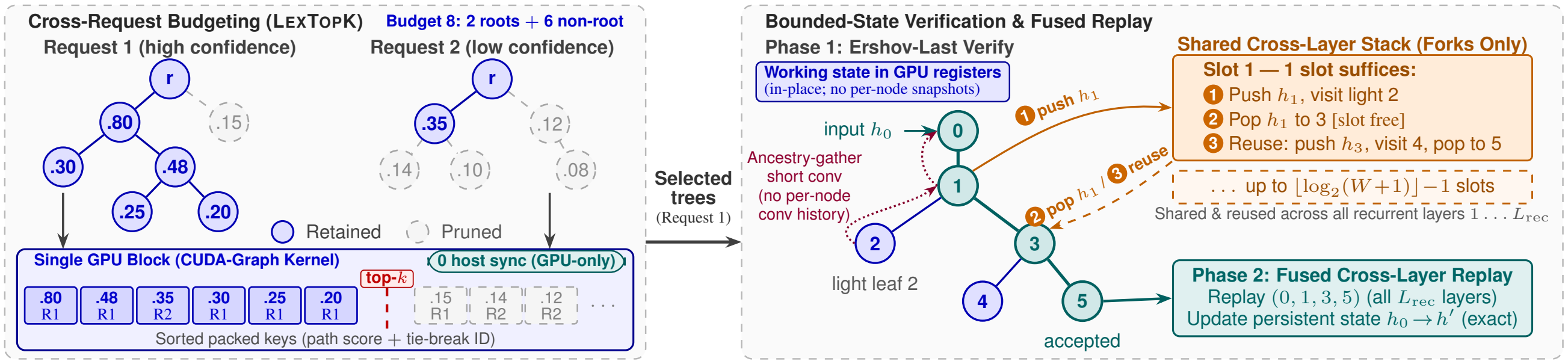

%% file: sections/02_related.tex
\section{Related Work and Positioning}
\label{sec:related}

\noindent\textbf{Tree verification and drafting.} SpecInfer verifies candidate branches via sequential residual rejection~\citep{miao2023specinfer}, while SpecExec~\citep{svirschevski2024specexec} and Sequoia~\citep{chen2024sequoia} analyze target-driven execution and expected-token tree optimization. \citet{hu2026_2610_11750} established the sharp fixed-tree lossless coverage ceiling; given the batch's realized candidate trees and cross-request pruning, Proposition~\ref{thm:dichotomy} specifies when expected output length remains additive across requests (\S\ref{app:thm1}). On the drafting side, EAGLE-2, OPT-Tree, DySpec, DDTree, Multi-Future Drafting, DForkTree, and Arbora adapt or score branching topology~\citep{li2024eagle2,wang2024_2406_17276,xiong2024_2410_11744,ringel2026_2604_12989,huang2026multifuture,zheng2026dforktree,wang2026arbora}, Yggdrasil bridges dynamic trees with static graphs~\citep{guan2025_2512_23858}, Weaver builds conditional trees with rollback-free GDN verification in SGLang~\citep{oda2026weaver}, and \citet{li2026_2608_02123} condition semi-autoregressive blocks on parent branches.

\noindent\textbf{Cross-request speculative budgeting.} Twig ranks nodes across requests by draft path probability using device-side top-$k$ and scatter~\citep{wang2026twig}, while D3Tree retains all nodes tied at the batch cutoff~\citep{nie2026d3tree}. \LexTopK{} orders tied nodes by request and topological IDs so every feasible budget yields a deterministic, ancestor-closed selection matching a frontier queue. DSpark ranks linear prefixes by survival probability~\citep{cheng2026dspark}; AdaServe allocates budget under latency SLOs before distributing remaining capacity~\citep{li2025adaserve}, while our floor reserves nodes before global selection (\S\ref{sec:lextopk}). Orthogonal work models latency, experts, and acceptance or calibration~\citep{chen2026dscale,liu2026dcut,wang2026curvek,cao2026specfit,xie2026ecospec,pan2026evict,liu2026adaspark,he2026valuspec,gandhi2026cadence,pan2026budget,guo2017calibration}.

\noindent\textbf{Recurrent and hybrid state management.} Early hybrid verifiers targeted chains~\citep{wang2024mamballama,wu2024snakes}, with ReplaySSM~\citep{liou2026replayssm} enabling rollback via cached inputs and SketchSSM~\citep{kwon2026sketchssm} reducing state-read traffic via compact sketches. On branching trees, D3Tree stages states for all non-root nodes and replays the accepted path~\citep{nie2026d3tree}, whereas \TreeStack{} saves only necessary fork states up to the \ErshovLast{} bound. LumoTree~\citep{ma2026lumotree}, SpecLA~\citep{wang2026specla}, STree~\citep{wu2025stree}, and HybridSpec~\citep{wang2026hybridspec} explore path-parallel verification, compact factors, or hybrid scheduling, while Twig and TreeWY factorize tree recurrences in parallel~\citep{wang2026twig,ghantasala2026treewy}. Building on Horton--Strahler numbering~\citep{ershov1958programming,sethi1970generation,flajolet1979registers}, \TreeStack{} unifies exact sequential transitions, an optimal shared stack without verification recomputation, two-launch fused replay, and single-block \LexTopK{} across GDN, KDA, and Mamba-2.

%% file: sections/03_budgeting_and_lextopk.tex
\section{Additive Verification Contracts and \LexTopK{} Tree Budgeting}
\label{sec:budgeting}

\subsection{Fixed-Tree Coverage and Additive Subtree Pruning}
\label{sec:fixed_tree}

Following Figure~\ref{fig:architecture}, we select budgeted subtrees across $C_{\mathrm{act}}$ active requests (\S\ref{sec:budgeting}) before bounded-state verification (\S\ref{sec:stackgdn}). Let $T_{i,0}$ be request $i$'s rooted candidate tree ($|T_{i,0}|\le W$, root $0$), and let $\mathcal F$ record the realized forest $\{T_{i,0}\}_{i=0}^{C_{\mathrm{act}}-1}$, path scores, selected ancestor-closed subtrees $\{S_i\}_{i=0}^{C_{\mathrm{act}}-1}$ ($0\in S_i\subseteq T_{i,0}$, $\sum_i |S_i|\le M_{\mathrm{act}}$), and sibling orders fixed before verification draws. Let $P_i(\cdot\mid u)$ denote the target next-token distribution for request $i$ at prefix $u$. A path verifier is \emph{conditionally lossless} if its accepted non-root nodes form a matching prefix path of the emitted block and that block, extended by target decoding, follows $P_i$ given $\mathcal F$.

\begin{proposition}[Fixed-Tree Coverage and Target-Only Additivity]
\label{thm:dichotomy}
Fix an ancestor-closed subtree $S_i\ni 0$ with distinct sibling token IDs at each prefix, and let $L(S_i)$ count accepted non-root tokens plus one bonus token. Without EOS or length truncation, every conditionally lossless path verifier satisfies~\citep{svirschevski2024specexec,hu2026_2610_11750}
\begin{equation}
  \label{eq:modularity}
\begin{aligned}
\E[L(S_i)\mid\mathcal F] &\le 1 + \sum_{v\in S_i\setminus\{0\}} \pi_{i,v}, \\
\pi_{i,v} &= \prod_{(u\to x)\in\mathrm{path}(v)} P_i(x\mid u).
\end{aligned}
\end{equation}
Target-Only verification---sampling directly from $P_i(\cdot\mid u)$ at each reached prefix $u$, advancing to the matching retained child if present, and otherwise emitting that token and stopping---is conditionally lossless given $\mathcal F$ and attains equality in~\eqref{eq:modularity} for every such $S_i$ and every sibling order.
\end{proposition}

Under Target-Only verification, keeping $v$ (given its parent) adds $\pi_{i,v}$ to expected length independently of other branches and requests, so $\E[\sum_i L(S_i)\mid\mathcal F]=C_{\mathrm{act}}+\sum_i\sum_{v\in S_i\setminus\{0\}}\pi_{i,v}$; ideal selection maximizes $\sum_i\sum_{v\in S_i\setminus\{0\}}\pi_{i,v}$ subject to $\sum_i |S_i|\le M_{\mathrm{act}}$ (Appendix~\ref{app:thm1}).

\subsection{Cross-Request Path Scoring}

Because $\pi_{i,v}$ is unknown before verification, we score paths using drafter edge surrogates $\hat a_i(v\mid u)\in[0,1]$~\citep{li2024eagle2,li2025adaserve}:
\begin{equation}
\hat Q_{i,0}=1,\qquad \hat Q_{i,v}=\hat Q_{i,u}\hat a_i(v\mid u),
\label{eq:survival}
\end{equation}
with $u=\mathrm{parent}_i(v)$, where $\hat a_i(v\mid u)$ is a serial conditional probability or parallel branch score, giving monotone scores $0\le\hat Q_{i,v}\le\hat Q_{i,u}\le 1$ without tuning. \LexTopK{} maximizes total selected draft score---which coincides with expected batch output length under Target-Only verification whenever $\hat Q_{i,v}=\pi_{i,v}$---and we evaluate its end-to-end throughput impact in \S\ref{sec:budget_eval}.

\subsection{Single-Block Packed-Integer Selection (\LexTopK{})}
\label{sec:lextopk}

To select ancestor-closed subtrees, frontier queues~\citep{wang2024_2406_17276} unlock children serially, whereas monotone scores ($\hat Q_{i,v}\le\hat Q_{i,\mathrm{parent}_i(v)}$) enable parallel top-$k$~\citep{li2024eagle2,li2025adaserve}, but parent--child \texttt{float32} ties occur ($2{,}481/420{,}000$ DFlash-2 edges, $0.59\%$): on $r\to p\to q$ with $p,q$ both $0.50$ ($p<q$) and one slot after $r$, plain top-$1$ can pick $q$ without $p$ and thresholding $\ge 0.50$ overshoots, whereas \LexTopK{} picks $p$. For $C_{\max},W\ge 2$, let $b_C=\lceil\log_2 C_{\max}\rceil$, $b_W=\lceil\log_2 W\rceil$, $B=32+b_C+b_W$, $\mathrm{valid}_{i,v}=\mathbf{1}[(i,v)\text{ active non-root}]$ ($V_{\mathrm{valid}}$ total), and define the $(B{+}1)$-bit unsigned key
\begin{equation}
  \label{eq:lextopk}
\begin{aligned}
&\mathrm{key}(i,v) = \bigl(\mathrm{valid}_{i,v}\ll(32{+}b_C{+}b_W)\bigr) \\
&\quad {}|\;\bigl(\mathrm{bits32}(+0_{\mathrm{canon}}(\hat Q_{i,v}))\ll(b_C{+}b_W)\bigr) \\
&\quad {}|\;\bigl((C_{\max}{-}1{-}i)\ll b_W\bigr)\;|\;(W{-}1{-}v).
\end{aligned}
\end{equation}

\begin{proposition}[Optimal and Deterministic \textup{\LexTopK{}} Selection]
\label{thm:lextopk}
Assume $M_{\mathrm{act}}\ge C_{\mathrm{act}}$, ancestor-closed candidate trees, topological node IDs ($\mathrm{parent}_i(v)<v$), and finite nonnegative \texttt{float32} scores $0\le \hat Q_{i,v}\le \hat Q_{i,\mathrm{parent}_i(v)}\le 1$ ($-0.0\mathrm{f}\mapsto+0.0\mathrm{f}$). Retaining all $C_{\mathrm{act}}$ active roots and selecting the valid non-root nodes with the $k=\min\{M_{\mathrm{act}}-C_{\mathrm{act}},\,V_{\mathrm{valid}}\}$ largest keys in~\eqref{eq:lextopk} yields an ancestor-closed forest that maximizes $\sum_i\sum_{v\in S_i\setminus\{0\}} \hat Q_{i,v}$ under batch budget $M_{\mathrm{act}}$, matching a frontier priority queue extracting the lexicographically smallest tuple $(-\hat Q_{i,v},i,v)$ at every feasible budget (and maximizing expected batch-wide output length under Target-Only verification whenever $\hat Q_{i,v}=\pi_{i,v}$ by Proposition~\ref{thm:dichotomy}).
\end{proposition}

When $k{=}0$, only active roots are retained. Single-block in-register bitonic sorting of $C_{\max}W$ keys and thresholding $\mathrm{key}(i,v)\ge\mathrm{sorted\_keys}[k{-}1]$ yields exact top-$k$ non-root nodes without overshoot or host synchronization (Algorithm~\ref{alg:lextopk}). Under $M_{\mathrm{act}}\ge\sum_i m_i$ ($m_i=\min\{m_{\min},|T_{i,0}|\}$), an optional floor $m_{\min}>1$ sets bit $B{+}1=33{+}b_C{+}b_W$ on each request's top $t_i=m_i-1$ valid non-root keys (fitting \texttt{uint64} for $b_C{+}b_W\le 30$; Appendix~\ref{app:thm2}). At $C_{\max}{=}32,W{=}16$ ($512$ keys), keys use $43$ bits including the floor bit; a single block can sort $1{,}024$ keys for $64$ requests with up to $16$ nodes each (larger batches sort the same \texttt{uint64} keys across blocks). At $\bar m{=}W$, native trees bypass packing into \ErshovLast{}.

\begin{algorithm}[t]
\caption{Single-Block Packed-Integer \LexTopK{} Selection}
\label{alg:lextopk}
\small
\begin{algorithmic}[1]
\REQUIRE Forest ($C_{\mathrm{act}}{\le}C_{\max}$, each tree $\le W$ nodes), topological parents, finite, nonnegative, monotone \texttt{float32} scores $\hat Q$, ancestor-closed validity, $M_{\mathrm{act}}{\ge}\sum_{i=0}^{C_{\mathrm{act}}-1} m_i$ ($m_i{=}\min\{m_{\min},|T_{i,0}|\}$; $M_{\mathrm{act}}{\ge}C_{\mathrm{act}}$ for $m_{\min}{=}1$)
\STATE Canonicalize $-0.0\mathrm{f}\!\mapsto\!+0.0\mathrm{f}$; set $\mathrm{valid}_{i,v}=1$ for valid non-root nodes ($v>0$) of active requests ($i<C_{\mathrm{act}}$), and $0$ otherwise.
\STATE Pack unsigned integer keys $\mathrm{key}(i,v)$ via~\eqref{eq:lextopk}.
\STATE \textbf{if} floor $m_{\min}>1$ \textbf{then} set bit $B{+}1$ on each active request's top $t_i=\min\{m_{\min},|T_{i,0}|\}-1$ valid non-root keys.
\STATE Bitonic-sort keys descending in registers within one GPU block; $k\gets\min\{M_{\mathrm{act}}-C_{\mathrm{act}},\,V_{\mathrm{valid}}\}$.
\STATE Retain all $C_{\mathrm{act}}$ active roots ($v=0$) and, if $k>0$, valid non-root nodes with $\mathrm{key}(i,v)\ge\mathrm{sorted\_keys}[k-1]$.
\STATE Compute per-request counts $n_i=|S_i|$ and cumulative offsets $\texttt{cu}$ on device.
\STATE \RETURN selected ancestor-closed subtrees $\{S_i\}$, counts $\{n_i\}$, offsets $\texttt{cu}$.
\end{algorithmic}
\end{algorithm}

%% file: sections/04_stackgdn_kernels.tex
\section{Bounded-State Verification and Fused Cross-Layer Replay}
\label{sec:stackgdn}

\subsection{Optimal \ErshovLast{} Stack Scheduling}
\label{sec:ershov}

\begin{algorithm}[t]
\caption{\TreeStack{} Bounded-State Verification and Fused Replay}
\label{alg:stackgdn}
\small
\begin{algorithmic}[1]
\REQUIRE Trees $\{S_i\}$ ($|S_i|\le W$), per-layer states $h_{0,i,\ell}$ and conv histories $H_{i,\ell}$, cross-layer shared stack $\mathcal B$ ($S(W)=\lfloor\log_2(W{+}1)\rfloor{-}1$ slots/req)
\item[]\textit{// 1.\ Precompute \textup{\ErshovLast{}} schedule \& $(K{-}1)$-ancestor links}
\FORALL{active requests $i$ in parallel}
  \STATE Compute $e(u)$ postorder via~\eqref{eq:ershov_recurrence}; build preorder \ErshovLast{} sorting fork children by increasing $(e(c),c)$ (max-demand last), setting $\mathrm{slot}(u)$ ($d{\ge}2$) and $\mathrm{reload}(u){\gets}\mathrm{slot}(\mathrm{parent}(u))$ on $c_2,\dots,c_d$ (freeing on $c_d$; $\bot$ else).
  \STATE For each retained $u\in S_i$, precompute $K{-}1$ indices into $S_i$ or prefix history.
\ENDFOR
\item[]\textit{// 2.\ Per-layer conv1d (\S4.2) \& bounded-stack recurrence (\S4.1)}
\FORALL{recurrent layers $\ell \in \{1,\dots,L_{\mathrm{rec}}\}$}
  \STATE For $i\in\{0,\dots,C_{\mathrm{act}}{-}1\}$ and $u\in S_i$, project $X_\ell[u]$ and $g_\ell[u]$.
  \STATE For each such pair $(i,u)$, apply the width-$K$ convolution using the precomputed indices (or $H_{i,\ell}$) to form $\tilde X_\ell[u]$ and stage $(X_\ell,\tilde X_\ell,g_\ell)[u]$.
  \FORALL{requests $i$ (heads/tiles) in parallel ($h\gets h_{0,i,\ell}$)}
    \FOR{$u\in S_i$ in \ErshovLast{} order}
      \STATE \textbf{if}\ $\mathrm{reload}(u)\neq\bot$\ \textbf{then}\ $h\gets\mathcal B[i,\mathrm{reload}(u)]$\ \textbf{end if}
      \STATE $(h,y_\ell[u])\gets\Phi_\ell(h;\tilde X_\ell[u],g_\ell[u])$
      \STATE \textbf{if}\ $d(u)\ge 2$\ \textbf{then}\ $\mathcal B[i,\mathrm{slot}(u)]\gets h$\ \textbf{end if}
    \ENDFOR
  \ENDFOR
\ENDFOR
\item[]\textit{// 3.\ Post-sampling accepted-branch replay (\S4.3)}
\STATE Sample on each $S_i$, forming in-tree replay path $A_i$ incl.\ root $0$ (e.g., accepting $a,b$ plus bonus $z$ emits $(a,b,z)$ and sets $A_i{=}(0,a,b)$; $A_i{=}\emptyset$ is a no-op for skipped/inactive requests).
\STATE Launch two kernels total across all layers $\ell$ and nonempty $A_i$: one replays $h_{0,i,\ell}\!\to\!h'_{i,\ell}$ via $(\tilde X_\ell,g_\ell)$, one updates $H'_{i,\ell}$ via~\eqref{eq:suffix}.
\end{algorithmic}
\end{algorithm}

For one request and one recurrent layer on a nonempty rooted tree $T$ (root $r$ reading immutable prefix state $h_0$), we consider a single-pass model in which each node's state is computed once from its parent via $(h(u),y_\ell[u])=\Phi_\ell(h(\mathrm{parent}(u));\tilde X_\ell[u],g_\ell[u])$ as an indivisible, fixed-size unit retained until its last use (ruling out verification-time recomputation, lossy compression, or algebraic factorization; post-sampling commit replays only the accepted path, \S\ref{sec:ledger}). Beyond one working state (registers), $\mathrm{peakSlots}(\sigma)$ counts live auxiliary full-state slots in $\mathcal B$ (excluding 1D replay records in~\eqref{eq:workspace} and metadata).

Because a fork state stays buffered until its last child starts, sibling order governs peak slots. Node count alone misses fork pressure (a $3$-node chain needs $0$ auxiliary slots, whereas a $3$-node fork needs $1$). The recurrence uses the zero-based \emph{Horton--Strahler number}~\citep{ershov1958programming,sethi1970generation,flajolet1979registers}. In a top-down traversal, visiting a maximum-demand child last lets us release the parent's slot before processing that subtree (ordered deterministically by increasing $(e(c),c)$ in \ErshovLast{}; Algorithm~\ref{alg:stackgdn}).

\begin{theorem}[Minimum Auxiliary Live-State Storage for Recurrent Tree Verification]
\label{thm:ershov}
For any nonempty rooted tree $T$ with root $r$, define $e(u)$ recursively bottom-up: for a node $u$ with $d=d(u)$ children, let $c$ be its sole child when $d=1$ and let $a\ge b$ denote the two largest child demands (counting ties) when $d\ge 2$:
\begin{equation}
 e(u)=\begin{cases}
 0,&d=0,\\
 e(c),&d=1,\\
 \max\{a,\,b+1\},&d\ge 2,
 \end{cases}
 \label{eq:ershov_recurrence}
\end{equation}
and set $e(T)=e(r)$. Under the single-working-state model with no recomputation during verification above, among all valid schedules $\sigma$---including arbitrary non-DFS interleavings of child subtrees---the \textup{\ErshovLast{}} schedule attains $\min_\sigma \mathrm{peakSlots}(\sigma) = e(T)$, and for any integer $W\ge 1$ the tight worst-case bound is
\begin{equation}
 S(W) := \max_{1\le |T|\le W} e(T) = \lfloor\log_2(W+1)\rfloor - 1.
 \label{eq:ershov_bound}
\end{equation}
\end{theorem}

Proof in Appendix~\ref{app:thm3}. Thus $W{=}8$ and $W{=}16$ need at most $S(8){=}2$ and $S(16){=}3$ slots ($S(W){=}3$ for $15{\le}W{\le}30$). Since unary edges advance in registers, \ErshovLast{} also cuts full-state GPU-memory traffic well below the $2W{+}2$ transfers of per-node snapshots (Appendix~\ref{app:thm3}).

\subsection{Snapshot-Free Ancestry-Gather Short Convolution}

A width-$K$ causal depthwise short convolution ($K{=}4$ across GDN, KDA, Mamba-2) depends only on the current token and $K{-}1$ ancestors. Instead of materializing rolling windows, each node follows $K{-}1$ parent links (Algorithm~\ref{alg:stackgdn}) to gather pre-convolution channels $X_\ell$ from in-tree ancestors or immutable prefix history $H_i$ (omitting $\ell$ on $H_i, H'_i$); once sampling accepts $A_i$ (no-op if $A_i{=}\emptyset$), concatenating ($\Vert$) updates history:
\begin{equation}
 H_i' = \operatorname{suffix}_{K-1}\bigl(H_i\Vert X_\ell[A_i]\bigr).
 \label{eq:suffix}
\end{equation}

\subsection{Shared Storage and Cross-Layer Commit}
\label{sec:ledger}

Because verification reads immutable $(h_{0,i,\ell},H_{i,\ell})$ and frees fork slots per layer, all $L_{\mathrm{rec}}$ layers share one stack $\mathcal B$, while retaining per-layer compact 1D replay operands $(X_\ell,\tilde X_\ell,g_\ell)$ staged in-kernel so commit skips GEMMs and short convolution before writing $(h'_{i,\ell},H'_{i,\ell})$ once (Algorithm~\ref{alg:stackgdn}, \S\ref{app:thm3}). Across GDN, KDA, and Mamba-2, persistent 2D states, shared stack slots $\mathcal B$, and kernel register accumulators use FP32, whereas width-4 convolution histories and staged 1D replay operands use BF16. One GPU pointer table fuses commit across all three families into two parallel launches (state replay and short-convolution update, avoiding $2L_{\mathrm{rec}}$ launches). At $\bar m{=}W$, \ErshovLast{} runs on native trees (live arrays on Qwen; cached topology on Kimi/Nemotron); for $\bar m{<}W$, \LexTopK{}, scheduling, and ancestry run in one CUDA Graph without host synchronization.

For capacity $c$, $L_{\mathrm{rec}}$ recurrent layers, max tree size $W$, per-layer state $B_{\mathrm{state}}$, per-node replay $B_{\mathrm{rec}}$, and metadata $B_{\mathrm{meta}}(c,W,T_{\mathrm{ctx}})$, total workspace is
\begin{equation}
 B_{\mathrm{workspace}} \!=\! cS(W)B_{\mathrm{state}} + cL_{\mathrm{rec}}WB_{\mathrm{rec}} + B_{\mathrm{meta}}.
 \label{eq:workspace}
\end{equation}
In~\eqref{eq:workspace}, \ErshovLast{} cuts live slots $W{\to}S(W)$, cross-layer sharing removes $L_{\mathrm{rec}}$ from full-state memory, and $B_{\mathrm{rec}}\ll B_{\mathrm{state}}$ holds compact 1D replay; GDN, KDA, and Mamba-2 differ only in $\Phi_\ell$ and replay layout (\S\ref{app:memory}).

\begin{table*}[t]
\centering
\caption{Targets, recurrent layers ($L_{\mathrm{rec}}$), drafters, TP (standard, min-GPU), and $W{=}16,\mathrm{TP}{=}2$ payload (Static: per-node snapshots; $\mathrm{TP}{=}1$: $2{,}349.0\to 39.1$~MiB Qwen3.8; analytical $662.5\to 23.5$~MiB Kimi; Nemotron-3 $W{=}8$: $649.4\to 10.3$~MiB, $63.1\times$, $\mathrm{TP}{=}2$).}
\label{tab:setup}
\fontsize{7.3}{8.6}\selectfont
\renewcommand{\arraystretch}{0.90}
\setlength{\tabcolsep}{3.0pt}
\begin{tabular}{@{}lllll@{}}
\toprule
Target Model & Family ($L_{\mathrm{rec}}$) & Tree Drafter(s) & Serving TP & State Payload ($W{=}16, \mathrm{TP}{=}2$: Static$\to$\TreeStack{}) \\
\midrule
Qwen3.8-27B~\citep{qwen2026qwen38_27b} & GDN (48) & DFlash-2, MTP & 2, 1 & $1{,}174.5 \to 19.6$ MiB ($60.0\times$) \\
Qwen3.6-35B-A3B~\citep{qwen2026qwen36_35b_a3b} & GDN (30) & DFlash-2, MTP, EAGLE-3 & 2 & $491.3 \to 10.5$ MiB ($46.7\times$) \\
Kimi-Linear-48B-A3B~\citep{team2025_2510_26692} & KDA (20) & DFlash & 2 & $331.3 \to 11.8$ MiB ($28.2\times$) \\
Nemotron-3-Super-120B-FP8~\citep{chandiramani2026nemotron3super} & Mamba-2 (40) & DFlash & 4, 2 & $1{,}298.8 \to 18.6$ MiB ($69.9\times$) \\
\bottomrule
\end{tabular}
\end{table*}
\input{figures/fig2_serving_summary}

%% file: figures/fig2_serving_summary.tex
\begin{figure*}[t]
\centering
\begin{subfigure}[b]{0.470\textwidth}
\centering
\includegraphics[width=\linewidth]{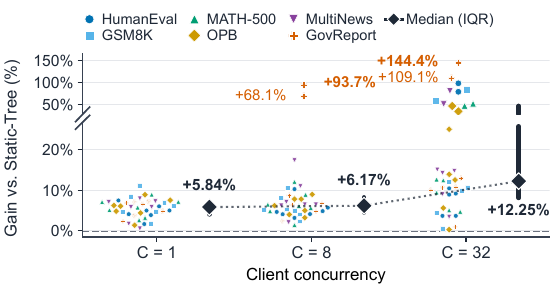}
\subcaption{Gain over Static-Tree across all 42 standard-TP configs.}
\label{fig:serving_summary_dist}
\end{subfigure}\hfill
\begin{subfigure}[b]{0.380\textwidth}
\centering
\includegraphics[width=\linewidth]{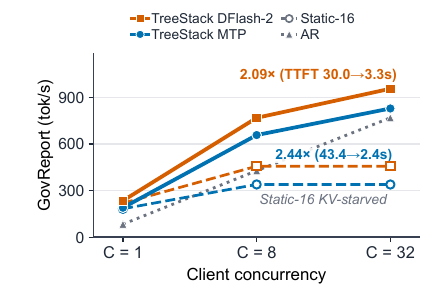}
\subcaption{Qwen3.8-27B GovReport under KV scarcity.}
\label{fig:serving_summary_gov}
\end{subfigure}
\caption{Throughput gain vs.\ width-matched Static-Tree (per-node snapshots) across concurrency (80~GB NVIDIA GPUs, $C_{\max}{=}32$; Table~\ref{tab:e2e_serving}). Across all 126 standard-TP comparisons (42/42 per $C$), \TreeStack{} wins everywhere, with median gain rising from $+5.84\%$ ($C{=}1$) and $+6.17\%$ ($C{=}8$) to $+12.25\%$ ($C{=}32$). On Qwen3.8-27B GovReport ($C{=}32$), Static-16's small KV cache ($35.6\text{K}$--$42.1\text{K}$ tokens) fits only a few long requests at once and stalls throughput, whereas \TreeStack{} ($23.1\times$--$33.3\times$ larger KV cache) cuts median time to first token (TTFT) by $9.0\times$--$18.4\times$ and reaches $2.09\times$ ($+109.1\%$, \mbox{DFlash-2}) and $2.44\times$ ($+144.4\%$, MTP).}
\label{fig:serving_summary}
\end{figure*}

%% file: sections/05_experiments.tex
\section{Experimental Evaluation}
\label{sec:experiments}

\subsection{Experimental Setup}

We evaluate \TreeStack{} on NVIDIA GPUs with 80~GB of memory each across GDN, KDA, and Mamba-2 (Table~\ref{tab:setup}): $\mathrm{TP}{=}2$ on Qwen3.8-27B, Qwen3.6-35B-A3B, and Kimi-Linear-48B-A3B, $\mathrm{TP}{=}4$ on Nemotron-3-Super-120B-FP8 (ModelOpt W8A8 FP8 GEMMs; FP32 states, BF16 conv/KV, LM head, and draft model), and minimum-GPU deployments at $\mathrm{TP}{=}1$ on Qwen3.8-27B and $\mathrm{TP}{=}2$ on Nemotron-3-Super-120B-FP8. Drafters span parallel (DFlash~\citep{chen2026dflash}, \mbox{DFlash-2}~\citep{inco2026dflash2}) and serial trees (MTP~\citep{gloeckle2024mtp}, EAGLE-3~\citep{li2025eagle3}), scored via~\eqref{eq:survival} with zero tuning. All runs use SGLang's default overlap-scheduled runtime; single-turn runs disable prefix caching, while multi-turn runs (\S\ref{sec:cross_family_validation}, \S\ref{app:multiturn}) enable SGLang hybrid prefix caching~\citep{pan2025marconi} (\texttt{extra\_buffer}, \texttt{track\_interval=64}).

Baselines include autoregressive decoding (AR), width-matched per-node state-snapshot verification (\emph{Static-Tree}; Static-16 and Static-8 at $W{=}16$ and $8$), and linear-chain replay verification (\emph{Replay-Chain})~\citep{liou2026replayssm} (kernel controls: \S\ref{sec:fused_commit}, Tables~\ref{tab:h2_kernels},~\ref{tab:h42_fidelity}). Here $C$ is client concurrency (cap $C_{\max}{=}32$; active $C_{\mathrm{act}}{\le}C$), $W$ max tree size, $N$ draft size, and $m$ per-request budget ($\bar m{=}M_{\mathrm{act}}/C_{\mathrm{act}}$).

Main benchmarks use greedy decoding ($T{=}0$, $4{,}096$-token cap) on fixed 64-prompt subsets of HumanEval~\citep{chen2021humaneval}, GSM8K~\citep{cobbe2021gsm8k}, MATH-500~\citep{hendrycks2021math}, an 8-domain Open-PerfectBlend subset (OPB; \citealp{xu2024perfectblend,labonne2024openperfectblend}), GovReport~\citep{huang2021govreport}, and MultiNews~\citep{fabbri2019multinews}, giving the 48-row native-width matrix in Table~\ref{tab:e2e_serving} ($\bar m{=}W{=}16$ on Qwen/Kimi, $W{=}8$ on Nemotron-3, \LexTopK{} off; pruning in \S\ref{sec:budget_eval}). Every configuration runs in two reversed-order (AB/BA) passes across fresh warmed server boots (\S\ref{app:protocol}). HotpotQA~\citep{yang2018hotpotqa} and $T{>}0$ sampling appear in \S\ref{sec:public_benchmarks}--\S\ref{sec:h42}; throughput is total output tokens divided by wall time, mean acceptance length ($\mathrm{AL}$) counts tokens/step including the bonus token, and commit counts replayed nodes including the root.

\subsection{End-to-End Serving Performance and Memory Capacity}
\label{sec:public_benchmarks}

\begin{table*}[t]
\centering
\caption{48-row native-width serving throughput (tok/s, 80~GB NVIDIA GPUs, $C_{\max}{=}32$; $\mathrm{TP}{=}2$ Qwen/Kimi, $\mathrm{TP}{=}4,2$ Nemotron-3; $\bar m{=}W{=}16$ rows 1--36, $W{=}8$ rows 37--48, \LexTopK{} off). \TreeStack{} beats Static-Tree in 126/126 standard-TP cells and serves 18/18 Nemotron-3 $\mathrm{TP}{=}2$ OOM cells; last col: $C{=}32$ vs.\ Static (or $\times$AR on OOM); unrounded ratios/medians.}
\label{tab:e2e_serving}
\scriptsize
\renewcommand{\arraystretch}{0.74}
\setlength{\tabcolsep}{3.6pt}
\setlength{\aboverulesep}{0.05ex}
\setlength{\belowrulesep}{0.05ex}
\begin{tabular}{@{}lllrrrrrrrrrrr@{}}
\toprule
 & & & \multicolumn{4}{c}{$C=1$ (Single-Request)} & \multicolumn{3}{c}{$C=8$ (Moderate)} & \multicolumn{4}{c}{$C=32$ (High Concurrency)} \\
\cmidrule(lr){4-7}\cmidrule(lr){8-10}\cmidrule(lr){11-14}
Model & Drafter & Benchmark & AR & Static & \TreeStack{} & $\times$AR & AR & Static & \TreeStack{} & AR & Static & \TreeStack{} & vs.\ Static \\
\midrule
\multirow{12}{*}{\rotatebox[origin=c]{90}{Qwen3.8-27B}}
 & \multirow{6}{*}{DFlash-2} & HumanEval & 86.3 & 501.8 & 532.0 & $6.16\times$ & 438.1 & 1,435.2 & 1,517.0 & 659.3 & 1,631.7 & 3,227.4 & $\mathbf{+97.8\%}$ \\
 &  & GSM8K & 87.1 & 448.0 & 475.3 & $5.46\times$ & 521.1 & 1,554.1 & 1,679.4 & 1,188.5 & 1,923.7 & 3,520.0 & $\mathbf{+83.0\%}$ \\
 &  & MATH-500 & 88.8 & 513.3 & 559.1 & $6.30\times$ & 525.3 & 2,062.8 & 2,246.6 & 1,074.5 & 2,544.2 & 3,854.2 & $\mathbf{+51.5\%}$ \\
 &  & OPB & 88.8 & 310.1 & 337.7 & $3.80\times$ & 539.2 & 1,375.6 & 1,444.0 & 1,026.1 & 1,854.7 & 2,709.9 & $\mathbf{+46.1\%}$ \\
 &  & MultiNews & 86.7 & 226.6 & 244.7 & $2.82\times$ & 544.7 & 937.9 & 1,041.0 & 1,218.7 & 995.0 & 1,496.2 & $\mathbf{+50.4\%}$ \\
 &  & GovReport & 83.5 & 218.8 & 234.5 & $2.81\times$ & 427.6 & 456.8 & 768.1 & 768.5 & 456.9 & 955.3 & $\mathbf{+109.1\%}$ \\
\cmidrule(lr){2-14}
 & \multirow{6}{*}{MTP} & HumanEval & 86.3 & 220.7 & 231.7 & $2.68\times$ & 438.1 & 836.0 & 921.9 & 659.3 & 808.5 & 1,442.9 & $\mathbf{+78.5\%}$ \\
 &  & GSM8K & 87.1 & 222.5 & 232.8 & $2.67\times$ & 521.1 & 937.7 & 1,036.5 & 1,188.5 & 1,104.1 & 1,736.2 & $\mathbf{+57.3\%}$ \\
 &  & MATH-500 & 88.8 & 236.6 & 248.6 & $2.80\times$ & 525.3 & 1,100.2 & 1,233.5 & 1,074.5 & 1,366.8 & 2,002.6 & $\mathbf{+46.5\%}$ \\
 &  & OPB & 88.8 & 205.1 & 214.1 & $2.41\times$ & 539.2 & 964.2 & 1,050.6 & 1,026.1 & 1,298.5 & 1,737.3 & $\mathbf{+33.8\%}$ \\
 &  & MultiNews & 86.7 & 184.4 & 195.2 & $2.25\times$ & 544.7 & 745.7 & 875.3 & 1,218.7 & 764.2 & 1,380.8 & $\mathbf{+80.7\%}$ \\
 &  & GovReport & 83.5 & 182.8 & 189.6 & $2.27\times$ & 427.6 & 339.3 & 657.2 & 768.5 & 338.9 & 828.3 & $\mathbf{+144.4\%}$ \\
\midrule
\multirow{18}{*}{\rotatebox[origin=c]{90}{Qwen3.6-35B-A3B}}
 & \multirow{6}{*}{DFlash-2} & HumanEval & 269.1 & 803.0 & 834.1 & $3.10\times$ & 984.7 & 1,892.3 & 1,952.0 & 1,338.6 & 3,908.2 & 4,316.8 & $\mathbf{+10.5\%}$ \\
 &  & GSM8K & 285.9 & 750.9 & 835.1 & $2.92\times$ & 1,050.2 & 2,054.3 & 2,137.8 & 1,973.3 & 5,134.3 & 5,643.0 & $\mathbf{+9.9\%}$ \\
 &  & MATH-500 & 303.4 & 879.3 & 930.0 & $3.07\times$ & 1,190.5 & 2,665.8 & 2,794.8 & 1,986.1 & 4,560.5 & 4,991.0 & $\mathbf{+9.4\%}$ \\
 &  & OPB & 301.9 & 517.3 & 548.6 & $1.82\times$ & 1,203.6 & 1,754.9 & 1,824.7 & 1,859.8 & 3,128.6 & 3,564.6 & $\mathbf{+13.9\%}$ \\
 &  & MultiNews & 291.0 & 411.5 & 435.5 & $1.50\times$ & 1,157.5 & 1,365.6 & 1,462.2 & 2,198.1 & 2,300.2 & 2,628.3 & $\mathbf{+14.3\%}$ \\
 &  & GovReport & 281.5 & 417.8 & 446.5 & $1.59\times$ & 1,083.6 & 1,334.0 & 1,419.0 & 1,745.6 & 1,946.8 & 2,141.2 & $\mathbf{+10.0\%}$ \\
\cmidrule(lr){2-14}
 & \multirow{6}{*}{MTP} & HumanEval & 269.1 & 390.1 & 406.1 & $1.51\times$ & 984.7 & 1,126.1 & 1,172.0 & 1,338.6 & 1,830.5 & 1,993.8 & $\mathbf{+8.9\%}$ \\
 &  & GSM8K & 285.9 & 398.0 & 416.7 & $1.46\times$ & 1,050.2 & 1,210.9 & 1,239.2 & 1,973.3 & 1,942.9 & 2,150.3 & $\mathbf{+10.7\%}$ \\
 &  & MATH-500 & 303.4 & 429.7 & 460.1 & $1.52\times$ & 1,190.5 & 1,493.8 & 1,585.6 & 1,986.1 & 2,405.2 & 2,710.3 & $\mathbf{+12.7\%}$ \\
 &  & OPB & 301.9 & 379.6 & 403.3 & $1.34\times$ & 1,203.6 & 1,343.2 & 1,426.5 & 1,859.8 & 2,031.0 & 2,285.6 & $\mathbf{+12.5\%}$ \\
 &  & MultiNews & 291.0 & 333.4 & 357.6 & $1.23\times$ & 1,157.5 & 1,191.2 & 1,265.1 & 2,198.1 & 2,044.7 & 2,346.7 & $\mathbf{+14.8\%}$ \\
 &  & GovReport & 281.5 & 344.6 & 367.4 & $1.30\times$ & 1,083.6 & 1,149.1 & 1,227.3 & 1,745.6 & 1,637.3 & 1,813.3 & $\mathbf{+10.7\%}$ \\
\cmidrule(lr){2-14}
 & \multirow{6}{*}{EAGLE-3} & HumanEval & 269.1 & 393.1 & 412.8 & $1.53\times$ & 984.7 & 1,186.4 & 1,241.4 & 1,338.6 & 1,806.4 & 1,972.1 & $\mathbf{+9.2\%}$ \\
 &  & GSM8K & 285.9 & 397.9 & 431.3 & $1.51\times$ & 1,050.2 & 1,275.6 & 1,342.3 & 1,973.3 & 2,382.1 & 2,668.7 & $\mathbf{+12.0\%}$ \\
 &  & MATH-500 & 303.4 & 470.5 & 485.4 & $1.60\times$ & 1,190.5 & 1,607.5 & 1,711.4 & 1,986.1 & 2,498.5 & 2,810.0 & $\mathbf{+12.5\%}$ \\
 &  & OPB & 301.9 & 381.4 & 399.8 & $1.32\times$ & 1,203.6 & 1,318.5 & 1,421.5 & 1,859.8 & 1,832.7 & 2,292.4 & $\mathbf{+25.1\%}$ \\
 &  & MultiNews & 291.0 & 306.0 & 311.2 & $1.07\times$ & 1,157.5 & 1,106.0 & 1,177.2 & 2,198.1 & 1,888.9 & 2,173.8 & $\mathbf{+15.1\%}$ \\
 &  & GovReport & 281.5 & 318.3 & 333.4 & $1.18\times$ & 1,083.6 & 1,072.5 & 1,166.2 & 1,745.6 & 1,567.5 & 1,770.8 & $\mathbf{+13.0\%}$ \\
\midrule
\multirow{6}{*}{\rotatebox[origin=c]{90}{\scalebox{0.78}{Kimi-Linear}}}
 & \multirow{6}{*}{DFlash} & HumanEval & 336.2 & 173.8 & 186.8 & $0.56\times$ & 933.8 & 597.1 & 621.6 & 1,168.7 & 799.4 & 828.7 & $\mathbf{+3.7\%}$ \\
 &  & GSM8K & 311.8 & 168.4 & 180.1 & $0.58\times$ & 871.0 & 630.5 & 661.8 & 1,569.3 & 1,340.3 & 1,398.9 & $\mathbf{+4.4\%}$ \\
 &  & MATH-500 & 355.9 & 336.9 & 361.0 & $1.01\times$ & 1,241.1 & 1,443.3 & 1,524.5 & 2,219.5 & 2,659.8 & 2,794.1 & $\mathbf{+5.0\%}$ \\
 &  & OPB & 355.1 & 140.3 & 150.9 & $0.42\times$ & 1,060.0 & 484.9 & 522.7 & 1,602.0 & 784.4 & 786.5 & $\mathbf{+0.3\%}$ \\
 &  & MultiNews & 317.6 & 90.0 & 96.3 & $0.30\times$ & 898.8 & 384.2 & 409.1 & 1,540.4 & 766.1 & 792.3 & $\mathbf{+3.4\%}$ \\
 &  & GovReport & 298.7 & 90.6 & 97.0 & $0.32\times$ & 830.7 & 374.1 & 392.1 & 1,155.1 & 599.8 & 663.7 & $\mathbf{+10.7\%}$ \\
\midrule
\multirow{12}{*}{\rotatebox[origin=c]{90}{Nemotron-3}}
 & \multirow{6}{*}{DFlash\,(TP4)} & HumanEval & 170.5 & 246.6 & 250.7 & $1.47\times$ & 763.4 & 921.7 & 966.4 & 1,239.6 & 1,684.9 & 1,746.6 & $\mathbf{+3.7\%}$ \\
 &  & GSM8K & 162.5 & 242.0 & 246.3 & $1.52\times$ & 666.7 & 763.4 & 803.8 & 1,193.6 & 2,048.2 & 2,059.0 & $\mathbf{+0.5\%}$ \\
 &  & MATH-500 & 172.4 & 261.9 & 268.7 & $1.56\times$ & 783.3 & 976.7 & 990.7 & 1,370.6 & 1,851.8 & 1,938.9 & $\mathbf{+4.7\%}$ \\
 &  & OPB & 174.3 & 210.7 & 213.5 & $1.22\times$ & 854.1 & 871.3 & 899.3 & 1,643.8 & 1,905.6 & 2,012.6 & $\mathbf{+5.6\%}$ \\
 &  & MultiNews & 169.7 & 195.2 & 196.3 & $1.16\times$ & 793.3 & 787.4 & 803.7 & 1,535.9 & 1,499.8 & 1,635.1 & $\mathbf{+9.0\%}$ \\
 &  & GovReport & 166.5 & 203.0 & 207.6 & $1.25\times$ & 750.7 & 778.8 & 797.6 & 1,237.8 & 1,345.8 & 1,358.5 & $\mathbf{+0.9\%}$ \\
\cmidrule(lr){2-14}
 & \multirow{6}{*}{DFlash\,(TP2)} & HumanEval & 152.0 & OOM & 213.6 & $1.40\times$ & 572.1 & OOM & 734.7 & 903.1 & OOM & 1,362.9 & \textbf{OOM ($1.51\times$)} \\
 &  & GSM8K & 144.7 & OOM & 215.2 & $1.49\times$ & 523.5 & OOM & 657.9 & 851.3 & OOM & 1,615.7 & \textbf{OOM ($1.90\times$)} \\
 &  & MATH-500 & 153.3 & OOM & 227.9 & $1.49\times$ & 588.9 & OOM & 792.4 & 954.6 & OOM & 1,531.5 & \textbf{OOM ($1.60\times$)} \\
 &  & OPB & 154.0 & OOM & 183.6 & $1.19\times$ & 615.6 & OOM & 685.6 & 1,119.9 & OOM & 1,509.2 & \textbf{OOM ($1.35\times$)} \\
 &  & MultiNews & 150.2 & OOM & 166.7 & $1.11\times$ & 587.6 & OOM & 600.5 & 1,051.8 & OOM & 1,210.2 & \textbf{OOM ($1.15\times$)} \\
 &  & GovReport & 145.0 & OOM & 174.1 & $1.20\times$ & 512.7 & OOM & 568.2 & 790.6 & OOM & 934.6 & \textbf{OOM ($1.18\times$)} \\
\bottomrule
\end{tabular}
\end{table*}

\paragraph{Memory Reclamation and KV Capacity.}
\label{sec:cross_family_validation}
\ErshovLast{} scheduling and cross-layer stack sharing (with 1D replay) cut recurrent payload by $28.2\times$--$69.9\times$ vs.\ Static-Tree across all four targets (Table~\ref{tab:setup}). On Qwen3.8-27B (48 layers, $\mathrm{TP}{=}2, W{=}16$; Static-16: $1{,}152.0{+}22.5{=}1{,}174.5$~MiB), \ErshovLast{} cuts per-layer slots $16\to 3$ ($1{,}152.0\to 216.0$~MiB, $5.3\times$) and sharing collapses all $48$ layers onto one $4.5$~MiB stack ($256\times$ on 2D state); adding $15.1$~MiB replay gives $19.6$~MiB ($60.0\times$, vs.\ $39.1$~MiB for a shared 16-slot buffer with replay; Table~\ref{tab:byte_ledger}, \S\ref{app:memory}). In single-turn benchmarks, freed GPU memory expands startup KV capacity by $23.1\times$--$33.3\times$ on Qwen3.8-27B and $1.40\times$--$1.99\times$ on the other targets, eliminating Static-Tree startup OOMs---enabling 2-GPU Nemotron-3 serving across all six tasks at $1.02\times$--$1.90\times$ AR (18/18 cells in Table~\ref{tab:e2e_serving}), single-GPU Qwen3.8-27B serving at $1.69\times$--$2.15\times$ AR, and memory-capped Kimi serving (Table~\ref{tab:startup_kv}, \S\ref{app:memory})---and allowing full-batch concurrency on long-context 27B inputs (Figure~\ref{fig:serving_summary}b).

\paragraph{Multi-Turn Hybrid Prefix Caching.}
We also evaluate four-turn OPB and GovReport serving under hybrid prefix caching on Qwen3.8-27B and Qwen3.6-35B-A3B ($C{\in}\{1,8,32\}, W{=}16, \mathrm{TP}{=}2$, \mbox{DFlash-2}; Table~\ref{tab:multiturn_radix}, \S\ref{app:multiturn}). When both caches fit the working set (Qwen3.6-35B-A3B OPB, ${\sim}96\%$ follow-up hits), \TreeStack{}-16 still achieves $1.04\times$--$1.06\times$ Static-16 throughput from lower verification overhead. Under larger working sets (Qwen3.6-35B-A3B GovReport and both Qwen3.8-27B workloads), Static-16 suffers heavy cache evictions and caps Qwen3.8-27B request capacity at $5$, whereas \TreeStack{}-16 sustains $95.9\%$--$99.4\%$ follow-up hits at capacity $32$, cutting median time to first token (TTFT) by up to $45.9\times$ and median turn latency by up to $77\%$. Across all \textbf{12/12} settings, \TreeStack{}-16 outperforms both Static-16 ($1.04\times$--$2.92\times$) and AR ($1.42\times$--$3.41\times$).

\paragraph{Speedup Over Width-Matched Static-Tree.}
\label{sec:serial_tree_drafters}
In Table~\ref{tab:e2e_serving}, \TreeStack{} outperforms Static-Tree in all \textbf{126/126} standard-TP cells (\textbf{42/42} per $C{\in}\{1,8,32\}$), with median gain rising from $+5.84\%$ ($C{=}1$) and $+6.17\%$ ($C{=}8$) to $+12.25\%$ ($C{=}32$; Figure~\ref{fig:serving_summary}a). Weight streaming dominates at $C{=}1$, whereas at $C{\ge}8$ batching amortizes weights as Static-Tree snapshot traffic and KV scarcity grow, amplifying gains from larger active batches, lower memory traffic, and fused kernels (\S\ref{sec:fused_commit}). On 27B GovReport ($C{=}32$), Static-16's $35.6\text{K}$--$42.1\text{K}$-token KV cache holds only a few long prompts at once, leaving remaining requests waiting in the queue (median TTFT $30.0$--$43.4$~s vs.\ $2.4$--$3.3$~s for \TreeStack{}-16) and yielding $+109.1\%$ ($2.09\times$, \mbox{DFlash-2}) and $+144.4\%$ ($2.44\times$, MTP; Figure~\ref{fig:serving_summary}b).

\paragraph{Comparison Against AR Decoding.}
Across the 42 standard-TP rows, \TreeStack{} beats AR in \textbf{37/42}, \textbf{37/42}, and \textbf{36/42} cells at $C{=}1,8,32$ (up to $6.30\times$ on Qwen3.8-27B \mbox{DFlash-2} MATH-500 and $6.16\times$ on HumanEval), winning 30/30 ($C{=}1,8$) and 29/30 ($C{=}32$; sole near-tie $0.99\times$ on Qwen3.6-35B-A3B EAGLE-3 MultiNews) Qwen cells---including long-context $C{=}32$ tasks where Static-16 falls below AR in 8/10 cells---and all 18/18 Nemotron-3 $\mathrm{TP}{=}4$ cells. Cost overtakes or narrows benefit in three regimes: (i)~DFlash on 3B-active Kimi misses its post-TTFT $C{=}1$ break-even of ${\sim}5.2$ tokens ($5.30$ tokens on GSM8K; Table~\ref{tab:kimi_break_even}, \S\ref{app:e2e_cmp}) except MATH-500 ($\mathrm{AL}{=}5.39$, $1.01\times$ at $C{=}1$, $1.26\times$ at $C{=}32$); (ii)~${\sim}15\text{K}$-token HotpotQA prefills dominate ${\sim}5$-token answers ($0.97\times$--$0.99\times$ AR at $C{\ge}8$), while full-context draft/target KV reads narrow MultiNews/GovReport $C{=}32$ ratios ($0.99\times$--$1.24\times$ AR; sliding-window drafters~\citep{sadhukhan2025magicdec,yang2026longspec} curb draft KV); and (iii)~at $C{=}32$, verifying up to $512$ nodes/step motivates budget pruning (\S\ref{sec:budget_eval}).

\subsection{Budget Allocation}
\label{sec:budget_eval}

\paragraph{Uniform Width Pruning.}
Halving $W$ halves verified nodes per step ($C_{\mathrm{act}}W$) at a modest $\mathrm{AL}$ reduction. On Kimi-Linear-48B-A3B at $C{=}32$ ($W{:}\,16{\to}8$, \LexTopK{} off), throughput rises $+2.9\%$--$+25.5\%$ across all four tasks (Figure~\ref{fig:budget_pruning}, top): GSM8K flips above AR ($0.89\times{\to}1.12\times$, $+25.5\%$, $\mathrm{AL}$ $2.87{\to}2.66$), MATH-500 reaches $1.30\times$ ($+2.9\%$), HumanEval rises $+12.9\%$ ($0.71\times{\to}0.80\times$), and OPB rises $+25.0\%$ ($0.49\times{\to}0.61\times$, though $\mathrm{AL}{\approx}2.1$ trails AR even at $C{=}1$, $0.42\times$).

\begin{table}[t]
\centering
\caption{Layer-amortized $\bar m{=}8$ GDN diagnostic latency (ms; $\mathrm{TP}{=}2$; Pruned-Static = $\bar m{=}8$ snapshot; Chain = ReplaySSM).}
\label{tab:h2_kernels}
\fontsize{6.75}{7.8}\selectfont
\renewcommand{\arraystretch}{0.82}
\setlength{\tabcolsep}{1.35pt}
\begin{tabular}{@{}lrrrrrrr@{}}
\toprule
Model & $C$ & Static-16 & Pruned-Static & Chain & \TreeStack{} & Static-16/TS$\uparrow$ & TS/Chain$\downarrow$ \\
\midrule
\multirow{6}{*}{\shortstack[l]{Qwen3.8\\[-1pt]27B}}
 & $4$  & $5.02$  & $3.97$  & $2.56$ & $\mathbf{2.40}$ & $\mathbf{2.09\times}$ & $0.937\times$ \\
 & $8$  & $6.90$  & $6.30$  & $3.47$ & $\mathbf{3.29}$ & $\mathbf{2.10\times}$ & $0.949\times$ \\
 & $12$ & $11.66$ & $9.17$  & $4.40$ & $\mathbf{4.24}$ & $\mathbf{2.75\times}$ & $0.965\times$ \\
 & $16$ & $13.23$ & $11.26$ & $5.43$ & $\mathbf{5.33}$ & $\mathbf{2.48\times}$ & $0.982\times$ \\
 & $24$ & $20.03$ & $18.00$ & $\mathbf{7.00}$ & $7.06$ & $\mathbf{2.84\times}$ & $1.008\times$ \\
 & $32$ & $23.91$ & $21.81$ & $9.26$ & $\mathbf{9.12}$ & $\mathbf{2.62\times}$ & $0.985\times$ \\
\midrule
\multirow{6}{*}{\shortstack[l]{Qwen3.6\\[-1pt]35B-A3B}}
 & $4$  & $2.73$  & $2.25$  & $1.57$ & $\mathbf{1.47}$ & $\mathbf{1.86\times}$ & $0.933\times$ \\
 & $8$  & $3.56$  & $3.01$  & $1.76$ & $\mathbf{1.68}$ & $\mathbf{2.11\times}$ & $0.957\times$ \\
 & $12$ & $4.54$  & $3.59$  & $2.05$ & $\mathbf{1.96}$ & $\mathbf{2.31\times}$ & $0.959\times$ \\
 & $16$ & $5.68$  & $4.86$  & $2.30$ & $\mathbf{2.22}$ & $\mathbf{2.56\times}$ & $0.963\times$ \\
 & $24$ & $8.71$  & $7.75$  & $3.66$ & $\mathbf{3.62}$ & $\mathbf{2.41\times}$ & $0.989\times$ \\
 & $32$ & $10.58$ & $9.51$  & $4.32$ & $\mathbf{4.31}$ & $\mathbf{2.45\times}$ & $0.999\times$ \\
\bottomrule
\end{tabular}
\end{table}

\paragraph{Cross-Request \LexTopK{} Budgeting.}
Unlike uniform pruning, which truncates confident drafts while leaving low-confidence slots underused, \LexTopK{} reallocates the batch budget ($\bar m C_{\mathrm{act}}$ tokens/step) dynamically by path survival probability so confident requests finish sooner and free concurrency slots earlier. \LexTopK{} matches a serial frontier heap in all $421{,}100$ GPU checks ($2.24$--$3.78~\mu$s/block for pack, bitonic sort, threshold, offsets). On 64-request Qwen \mbox{DFlash-2} runs ($C{=}32$), \LexTopK{} ($\bar m{=}8, m_{\min}{=}4$) lifts 27B OPB by $+6.9\%$ over $W{=}16$ ($2{,}709.9{\to}2{,}897.1$~tok/s) and $+10.1\%$ over Uniform-8 ($2{,}632.3$), raises MultiNews by $+8.7\%$--$+15.9\%$ and GovReport by $+5.3\%$--$+5.9\%$ over $W{=}16$, and lifts 35B OPB by $+1.6\%$ over Uniform-8 ($\mathrm{AL}$ $3.74{\to}4.02$; Figure~\ref{fig:budget_pruning}, bottom). On sustained $256$-request streams across OPB, $1{:}1$, and four-dataset mixes covering $(\bar m,m_{\min}){\in}\{(8,4),(8,1),(6,2)\}$, \LexTopK{} wins \textbf{17/18} equal-budget comparisons over uniform allocation (\textbf{12/12} with $m_{\min}{\ge}2$), lifting batch throughput by $+0.4\%$--$+13.0\%$ and beating unpruned $W{=}16$ across all $6/6$ $1{:}1$ mix runs by up to $+9.0\%$, while raising $m_{\min}$ from $1$ to $4$ at $\bar m{=}8$ lowers 95th-percentile time per output token (TPOT) in 4/6 settings (Tables~\ref{tab:task_allocation}--\ref{tab:h16_lextopk}, \S\ref{app:lextopk}).

\input{figures/fig3_budget_pruning}

\subsection{Kernel Performance}
\label{sec:fused_commit}

\paragraph{Kernel and Two-Launch Fused Commit Scaling.}
Under the $\bar m{=}8$ GDN diagnostic (Table~\ref{tab:h2_kernels}), \TreeStack{} beats Static-16 by $1.86\times$--$2.84\times$ and Pruned-Static by $1.54\times$--$2.55\times$ while matching ReplaySSM Chain ($0.933\times$--$1.008\times$). On unpruned forward+staging ($C{\in}\{1,8,32\}$, 5 shapes/load), \TreeStack{} wins everywhere ($2.33\times$--$2.62\times$ GDN, $1.79\times$--$2.10\times$ KDA, $2.13\times$--$3.59\times$ Mamba-2). Two-launch fusion speeds up CUDA-Graph commit by $6.48\times$--$8.18\times$ on GDN ($C{=}1$) and $1.47\times$--$7.45\times$ on KDA and Mamba-2 over per-layer launches, at most $1.3\%$ slower than Static-Tree's direct snapshot copy ($\mathrm{AL}{\le}4, C{\le}8$), while the 3-slot stack speeds up $C{=}32$ verify $1.85\times$--$2.28\times$ vs.\ \texttt{Shared16-WE} across five Qwen shapes (Table~\ref{tab:commit_latency}, \S\ref{app:kernels}).

\paragraph{Branching Trees vs.\ Chains.}
At chain parity (Table~\ref{tab:h2_kernels}), branching gains over chains depend on side-branch quality and verification width (Figure~\ref{fig:tree_vs_chain}, \S\ref{app:e2e_cmp}). On Qwen \mbox{DFlash-2} ($W{=}16$ vs.\ 16-node Replay-Chain), coherent side branches win \textbf{35/36} 64-prompt cells across all six tasks (17/18 on 27B, $1.00\times$ tie on HumanEval $C{=}8$, $C{=}32$ median $1.77\times$, up to $2.44\times$; 18/18 on 35B, $C{=}32$ median $1.26\times$, up to $1.43\times$) plus $+13.4\%$ ($1.13\times$) on 164-prompt 27B HumanEval at $C{=}16$ (36/37 total). In contrast, DFlash~\citep{chen2026dflash} drafts future token positions in parallel in one block pass, so side branches add fewer accepted tokens than deeper chains and trail Replay-Chain ($0.49\times$--$0.89\times$ on Kimi at $W{=}16$; $0.61\times$--$0.87\times$ at $W{=}8, C{=}32$; $0.58\times$--$0.93\times$ on Nemotron-3 at $W{=}8$); realizing branching gains with parallel drafters therefore benefits from tree-aware training or branch selection~\citep{inco2026dflash2,li2026_2608_02123,nie2026d3tree,wang2026arbora}. For 4-step MTP/EAGLE-3 on Qwen, 16-node trees verify $3.2\times$ more tokens than 5-node chains, matching or edging chains only at $C{=}1$ on 27B MTP long-context tasks ($1.00\times$--$1.03\times$, 2/18) while 5-node chains lead under batching ($0.62\times$--$0.98\times$) since $\Delta\mathrm{AL}{<}0.9$ does not amortize $3.2\times$ tokens.

\subsection{Numerical Fidelity and Sampling}
\label{sec:h42}

\begin{table}[t]
\centering
\caption{Qwen Layer-0 error vs.\ SGLang reference ($4\text{K}$ nodes) and GDN verify+commit latency ($C{=}32, W{=}16$, excl.\ conv/QKV packing).}
\label{tab:h42_fidelity}
\fontsize{6.35}{7.4}\selectfont
\renewcommand{\arraystretch}{0.88}
\setlength{\tabcolsep}{1.25pt}
\begin{tabular}{@{}llrrrrr@{}}
\toprule
Model & Method & Max out & NRMSE & Max state & Top-1 flips & Lat.\ (ms) \\
\midrule
\multirow{3}{*}{\shortstack[l]{Qwen3.8\\[-1pt]27B}} & \TreeStack{} & $0$ & $0$ & $0$ & $0/4\text{K}$ ($0.00\%$) & $10.37$ \\
 & Twig-style FP32 & $1.22\mathrm{e}{-4}$ & $3.24\mathrm{e}{-5}$ & $4.77\mathrm{e}{-7}$ & $0/4\text{K}$ ($0.00\%$) & $101.92$ \\
 & Twig-style BF16 & $9.77\mathrm{e}{-4}$ & $3.21\mathrm{e}{-3}$ & $1.40\mathrm{e}{-2}$ & $45/4\text{K}$ ($1.13\%$) & $3.64$ \\
\midrule
\multirow{3}{*}{\shortstack[l]{Qwen3.6\\[-1pt]35B-A3B}} & \TreeStack{} & $0$ & $0$ & $0$ & $0/4\text{K}$ ($0.00\%$) & $4.36$ \\
 & Twig-style FP32 & $6.10\mathrm{e}{-5}$ & $3.50\mathrm{e}{-5}$ & $2.38\mathrm{e}{-7}$ & $1/4\text{K}$ ($0.03\%$) & $43.90$ \\
 & Twig-style BF16 & $2.44\mathrm{e}{-4}$ & $3.20\mathrm{e}{-3}$ & $5.48\mathrm{e}{-3}$ & $28/4\text{K}$ ($0.70\%$) & $1.56$ \\
\bottomrule
\end{tabular}
\end{table}

\input{figures/fig4_tree_vs_chain}

Against SGLang's reference, \TreeStack{} has $0.0$ operator error and $0/4\text{K}$ Layer-0 top-1 flips on Qwen (Table~\ref{tab:h42_fidelity}), with zero flips across all 20 KDA (both TP slices) and 40 Mamba-2 layers (\S\ref{app:fidelity}). Twig-style BF16-TC incurs $0.7\%$--$1.1\%$ Layer-0 flips; across 48 GDN settings at $W{=}16$, our Twig-style FP32 solver takes $2.4\times$--$17.6\times$ as long as \TreeStack{}, excluding short convolution and QKV packing~\citep{wang2026twig}. In single-request greedy decoding ($C{=}1$), \TreeStack{} and Static-Tree produce identical outputs across all $4{,}800$ paired BF16 requests on Qwen and Kimi, while FP8 Nemotron-3 matches mean $\mathrm{AL}$ within $0.04$ (\S\ref{app:fidelity}); multi-turn outputs likewise match whenever histories remain in cache (\S\ref{app:multiturn}). Under stochastic decoding ($T{\in}\{0.6,1.0\}$), prefix and 4-token binned $\chi^2$ checks ($0/200$ Holm--Bonferroni rejections, $\alpha{=}0.05$; \S\ref{app:fidelity}) find no significant AR differences; \TreeStack{} reaches $3.01\times$--$6.12\times$ (27B) and $1.80\times$--$3.05\times$ (35B) HumanEval throughput vs.\ matched-$T$ AR ($C{\in}\{1,8,32\}$).

\renewcommand{\topfraction}{0.9}
\renewcommand{\textfraction}{0.1}

%% file: figures/fig3_budget_pruning.tex
\begin{figure}[t]
\centering
\includegraphics[width=0.92\linewidth]{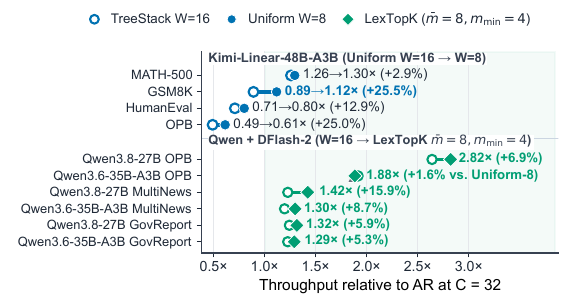}
\caption{High-concurrency ($C{=}32$) budget pruning vs.\ AR. \textbf{Top:} Uniform pruning ($W{:}\,16{\to}8$, \LexTopK{} off) on Kimi-Linear flips GSM8K above AR ($0.89{\to}1.12\times$), lifts MATH-500 to $1.30\times$, and gains $+2.9\%$--$+25.5\%$ across all four tasks. \textbf{Bottom:} \LexTopK{} ($\bar m{=}8, m_{\min}{=}4$) on 64 Qwen \mbox{DFlash-2} prompts lifts 27B OPB $+6.9\%$ over $W{=}16$ ($2{,}709.9{\to}2{,}897.1$~tok/s), MultiNews $+8.7\%$--$+15.9\%$, GovReport $+5.3\%$--$+5.9\%$, and 35B OPB $+1.6\%$ over Uniform-8.}
\label{fig:budget_pruning}
\end{figure}

%% file: figures/fig4_tree_vs_chain.tex
\begin{figure}[t]
\centering
\includegraphics[width=0.94\linewidth]{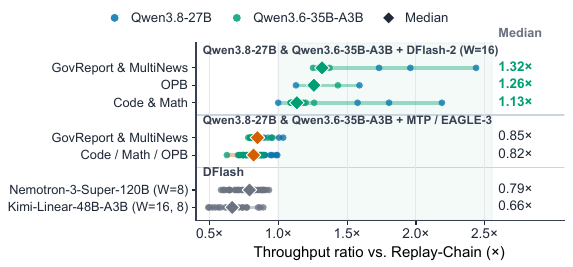}
\caption{Branching trees (\TreeStack{}) vs.\ Replay-Chains across drafters (149 cells; \S\ref{app:e2e_cmp}). Qwen \mbox{DFlash-2} ($W{=}16$) wins 36/37 cells across all six tasks ($1.25\times$ median, up to $2.44\times$); 4-step MTP/EAGLE-3 16-node trees match 5-node chains only at $C{=}1$ on 27B long-context tasks while chains lead under batching; DFlash trails Replay-Chain on Nemotron-3-Super-120B and Kimi-Linear-48B-A3B (58 cells).}
\label{fig:tree_vs_chain}
\end{figure}

%% file: sections/06_conclusion.tex
\section{Conclusion and Limitations}
\label{sec:conclusion}

\TreeStack{} achieves provably optimal auxiliary full-state storage for single-pass recurrent tree verification under the single-working-state model, outperforming width-matched per-node snapshot verification across every standard-TP configuration. Pairing cross-layer stack sharing with snapshot-free short convolution and fused state commit cuts state-memory traffic and launch overhead---accelerating recurrent verification kernels by $1.8\times$--$3.6\times$ so serving speeds up even when cache capacity is ample---while reducing recurrent verification memory by $28\times$--$70\times$. Across GDN, KDA, and Mamba-2, this memory reduction expands KV and prefix-cache capacity, eliminating minimum-GPU OOMs and long-input queuing while achieving $1.04\times$--$2.92\times$ snapshot-verifier throughput in multi-turn serving, and single-block \LexTopK{} budgeting lifts sustained equal-budget throughput by up to $13.0\%$ without host synchronization or operator approximation.

\paragraph{Limitations and Future Work.}
Because \TreeStack{} optimizes target-side verification without altering the drafter, gains still depend on draft quality and attention cost: beating AR requires accepted tokens to outweigh drafting and long-context KV reads, while beating chains requires coherent side branches (\S\ref{sec:public_benchmarks}--\S\ref{sec:fused_commit}). Future work includes sliding-window or branch-selective drafters and tiled shared-memory stack kernels.

%% file: sections/appendix_proofs.tex
\raggedbottom
\normalsize
\setlength{\parskip}{1.1pt}
\setlength{\abovedisplayskip}{3pt}
\setlength{\belowdisplayskip}{3pt}
\captionsetup{hypcap=false,font=small,skip=1.8pt}

\section{Proofs of Main Theoretical Results}
\label{app:proofs}

\subsection{Proposition~\ref{thm:dichotomy}: Fixed-Tree Coverage and Target-Only Additivity}
\label{app:thm1}

\noindent\textbf{Setup.}
Fix $\mathcal F$ as in \S\ref{sec:fixed_tree}, allowing each $S_i$ to depend on all drafts in the batch. Use fresh i.i.d.\ verification draws $U_{i,u}\sim\mathrm{Uniform}(0,1)$ independent of $\mathcal F$. At each reached prefix $u$, use the exact normalized target distribution $P_i(\cdot\mid u)$ for the full path to $u$. Path-dependent logits processors use that path without modifying shared batch state. Greedy decoding assigns unit mass to the chosen argmax. Assume distinct sibling token IDs and no truncation by EOS or a length cap.

\begin{proof}
\emph{Coverage bound.} For any conditionally lossless path verifier, extend request $i$'s block by ordinary target decoding to obtain $X$. For $v\in S_i\setminus\{0\}$, let $Z_{i,v}$ indicate acceptance. Acceptance requires a match to the length-$d_v$ path $\tau_v$, and conditional losslessness determines the match probability:
\[
 \Pr(Z_{i,v}=1\mid\mathcal F)\;\le\;\Pr(X_{1:d_v}=\tau_v\mid\mathcal F)\;=\;\pi_{i,v}.
\]
Summing over $v$ and adding one bonus token gives~\eqref{eq:modularity}, as in~\citet{svirschevski2024specexec} and~\citet{hu2026_2610_11750}.

\emph{Conditional losslessness of Target-Only.} At $u$, partition $[0,M)$ into intervals of length $P_i(x\mid u)$, one per retained child $x$, where $M$ is their total probability. If $U_{i,u}<M$, Target-Only follows the child whose interval contains $U_{i,u}$. Otherwise it draws a bonus token from $P_i(\cdot\mid u)$ conditioned on the unretained tokens and stops. For $M<1$, each unretained token $y$ thus has probability $(1-M)\cdot P_i(y\mid u)/(1-M)=P_i(y\mid u)$. For $M=1$, a miss is impossible. Given $\mathcal F$ and arrival at $u$, the next token therefore follows $P_i(\cdot\mid u)$, proving conditional losslessness.

\emph{Attaining the bound.} For every retained non-root node $v$, ancestor closure ensures that the entire path to $v$ is retained. Target-Only follows every matching retained child, so it accepts $v$ if and only if $X_{1:d_v}=\tau_v$. Thus $\Pr(Z_{i,v}=1\mid\mathcal F)=\pi_{i,v}$, giving equality in~\eqref{eq:modularity}. Linearity of conditional expectation gives the batch identity in \S\ref{sec:fixed_tree} even for dependent selections.
\end{proof}

\noindent\textbf{Pruning and sibling order.}
Under Target-Only, sibling order affects neither the target distribution nor expected length. Pruning preserves the distribution but can shorten the block. The same seed can yield different samples across trees.

\noindent\textbf{Reusing an unconditioned stored proposal after pruning.}
After deterministic pruning, $\mathcal F$ fixes the first candidate, so its conditional distribution is a point mass. Reusing the stored proposal $q$ can therefore bias sequential residual rejection~\citep{miao2023specinfer}. Starting from $s=p$, accept $x$ with probability $\min\{1,s(x)/q(x)\}$ and normalize $(s-q)_+$ on rejection to update $s$. If all tests fail, draw the bonus from $s$.

Let root $r$ have three leaf children $(a,b,c)$ in that order, with $p=(0.1,0.1,0.8)$ and $q=(0.2,0.1,0.7)$. Write $f(S)=\E[L(S)\mid\mathcal F]$. With $A=\{r,b\}$, the verifier always accepts $b$ despite $p(b)=0.1$, violating losslessness with $f(A)=2>1.1$. With $B=A\cup\{a\}$, the verifier accepts $a$ with probability $1/2$. Rejection leaves $s=(0,0,1)$, so $b$ cannot be accepted and $f(B)=3/2<f(A)$, violating monotonicity. Adding $c$ gives both sets length $2$, violating submodularity because $B$ gains $1/2$ while $A$ gains $0$. Averaging over sibling permutations changes only the mean for $B$ to $(2+3/2)/2=7/4$. Both monotonicity and submodularity still fail.

\subsection{Proposition~\ref{thm:lextopk}: Optimal and Deterministic \LexTopK{} Selection}
\label{app:thm2}

\begin{proof}
\emph{Key order.} For the scores in \S\ref{sec:lextopk}, unsigned \texttt{float32} encodings preserve order after mapping \texttt{-0.0f} to \texttt{+0.0f}. In~\eqref{eq:lextopk}, the validity bit ranks valid nodes first, and the reversed ID fields break ties uniquely. Thus descending key order matches ascending lexicographic order of $(-\hat Q_{i,v},i,v)$.

\emph{Closure and optimality.} All active roots are retained. Each non-root parent outranks its children by score or, on a tie, by smaller node ID. Every prefix is therefore ancestor-closed. The next node is always the highest-ranked frontier node, proving agreement with the frontier queue at every budget. The top $k$ nonnegative scores maximize the sum even without ancestry constraints, and their nodes form a feasible set. If $\hat Q_{i,v}=\pi_{i,v}$, Proposition~\ref{thm:dichotomy} also gives optimal expected batch output length under Target-Only.

\emph{Per-request floors.} For fixed feasible counts $n_i=|S_i|\ge m_i$ (\S\ref{sec:lextopk}), taking each request's first $n_i-1$ non-root nodes in local key order preserves ancestry and maximizes the total score. Since $n_i-1\ge t_i$, some optimum contains each request's first $t_i$ non-root nodes. Taking the top $k-\sum_i t_i$ remaining nodes globally then completes an optimum, since each parent is already retained or ranks ahead of its children.

\emph{Reservation bit.} Setting 0-indexed bit $B{+}1$ gives reserved nodes priority and requires $B{+}2=34{+}b_C{+}b_W\le 64$ bits (\texttt{uint64}) when $b_C{+}b_W\le 30$.
\end{proof}

\vspace{-4pt}\subsection{Theorem~\ref{thm:ershov}: Minimum Auxiliary Live-State Storage}
\label{app:thm3}

We consider a single-pass execution model in which each node's recurrent state is computed exactly once from its parent's state. Each state is treated as an indivisible, fixed-size storage unit and must be retained until its last use. In addition to one working state, we minimize the peak number of auxiliary state slots. For one request and one recurrent layer (\S\ref{sec:stackgdn}), the last child at a fork can reuse the parent's slot, explaining why~\eqref{eq:ershov_recurrence} adds one to the second-largest demand.

\begin{proof}
\emph{Upper bound.} Induct on tree size. A leaf needs no slots, and a unary root passes its working state to its child. At a fork $r$, let $a\ge b$ be the two largest child demands, counting ties. \ErshovLast{} saves $h(r)$ once and visits a child of demand $a$ last, starting the first child from the working state and reloading $h(r)$ before each subsequent child. Each earlier subtree needs at most $b$ slots plus one for the parent; the last reload frees that slot, so the peak is at most $\max\{a,b+1\}=e(r)$.

\emph{Lower bound for arbitrary interleavings.} Immediately after a node update, before any reload, count the earlier nodes that still have an unevaluated child. Each needs its own auxiliary slot because the working state holds the newly updated node. We prove by induction that this count reaches at least $e(r)$ in every valid schedule. Restricting the update order to a child subtree preserves its internal count at each of its updates, so leaf and unary cases follow immediately, and at a fork the subtree of demand $a$ alone forces a count of at least $a$. To see why $b+1$ is also necessary, consider the two subtrees of demands $a$ and $b$: call the one that \emph{finishes first} $X$ and the other $Y$. By induction, at some update in $X$ its internal count reaches at least $b$, while $Y$ is still unfinished even if the schedule alternates between them. Let $w$ be the first node of $Y$ updated after that instant; its parent lies in $\{r\}\cup Y$, has already been updated (as no update in $Y$ intervenes before $w$), and must retain its state for $w$, forcing one extra slot outside $X$. Thus every schedule needs at least $\max\{a,b+1\}$ slots.

\emph{Tightness.} Let $m(k)$ be the smallest tree size with demand at least $k$. Then $m(0)=1$. For $k\ge 1$, every child of a smallest such tree has demand below $k$ by minimality, so~\eqref{eq:ershov_recurrence} requires at least two children of demand $k-1$, giving $m(k)\ge 1+2m(k-1)$. Joining two smallest $(k-1)$-subtrees attains the bound, so $m(k)=1+2m(k-1)=2^{k+1}-1$ (attained by a perfect binary tree). The worst case is $S(W)=k$ exactly when $m(k)\le W < m(k+1)$, which gives~\eqref{eq:ershov_bound}.
\end{proof}

\noindent\textbf{Full-state transfers.}
On an $n$-node tree with $F$ forks, $U$ unary nodes ($d{=}1$), and $L$ leaves ($n=F+U+L$), \ErshovLast{} uses $F$ saves and $\sum_{u:d(u)>0}(d(u)-1)=(n-1)-(n-L)=L-1$ reloads. Including the initial read of $h_0$ gives $F+L=n-U$ forward transfers (empty commit), and a nonempty commit rereads $h_0$ and writes $h'$ once for $F+L+2=n-U+2\le n+2$ total transfers, compared with $2W+2$ at $n{=}W$ for per-node snapshots.

\noindent\textbf{Replay equivalence.}
Fix the path and the initial prefix state. Verification leaves $(h_{0,i,\ell},H_{i,\ell})$ unchanged; if replay and the sequential reference use identical operands, operations, and rounding at each step, induction along the path gives the same committed state (while~\eqref{eq:suffix} updates the short-convolution history). Across GDN, KDA, and Mamba-2, persistent 2D states, shared fork-stack slots, and register accumulators use FP32, while convolution histories and staged 1D replay operands use BF16 (empirical operator coverage in Appendix~\ref{app:fidelity}; under concurrent serving, dynamic batching can still change GEMM and attention reduction orders).

\vspace{-6pt}\section{Experimental Protocol and Supporting Results}
\label{app:ledger}
\renewcommand{\thetable}{\Alph{section}.\arabic{table}}
\renewcommand{\theHtable}{\Alph{section}.\arabic{table}}
\setcounter{table}{0}

\subsection{Evaluation Protocol}
\label{app:protocol}

\noindent\textbf{Runs and reproducibility.}
Experiments ran on SGLang \texttt{v0.5.20.dev430+gffe98a427} (PyTorch \texttt{2.13.0+cu130}, Triton \texttt{3.7.1}, FlashInfer \texttt{0.6.18}) under SGLang's default overlap-scheduled runtime with fixed weights, prompts, permutations, and decoding settings ($4{,}096$-token cap, $T{=}0$ unless noted). Fixed 64-prompt subsets (plus 48 HotpotQA prompts; OPB median $77.5$, max $805$ tokens) use deterministic slices (OPB $0$--$63$; MultiNews and GovReport length/ID-stratified). Each configuration ran in two reversed-order (AB/BA) passes on fresh server boots after an untimed full-concurrency warm-up and cache reset, and we report the two-pass mean throughput (total output tokens divided by wall time on identical $80$~GB NVIDIA GPUs and $\mathrm{TP}$ degree).

\noindent\textbf{Pass-to-pass repeatability.}
Across all evaluated configurations, the median relative throughput difference between the two reversed passes ($|y_1 - y_2|/\bar y$) was $1.1\%$, with $95.9\%$ of configurations within $10\%$.

\subsection{Recurrent Memory and KV Capacity}
\label{app:memory}

For packed GDN at $W{=}16$,~\eqref{eq:workspace} gives the workspace in bytes below, where $c$ is capacity, $H_v$ counts local value heads, $D_v\times D_k$ is state shape, and $D_{\mathrm{qkv}}$ is local projection width:
\[
 B_{\mathrm{workspace}} = \underbrace{4c\cdot 3H_vD_vD_k}_{\text{shared FP32 stack}} + \underbrace{2L_{\mathrm{rec}}c\cdot 16(2D_{\mathrm{qkv}}+2H_v)}_{\text{BF16 replay}} + \underbrace{B_{\mathrm{meta}}(c,16,T_{\mathrm{ctx}})}_{\text{metadata}}.
\]
For the replay term on the other recurrent families, KDA stages pre- and post-convolution $(q,k,v)$, channelwise decays, and per-head $\beta$, whereas Mamba-2 stages pre- and post-convolution $(x,B,C)$ and $\Delta t$. For budgeted packed-GDN ($\bar m{<}W, W{=}16$), $B_{\mathrm{meta}}(c,16,T_{\mathrm{ctx}})=c(3{,}792+16T_{\mathrm{ctx}})+16$ bytes: $868c{+}4$ for schedule and ancestry tables, $72c$ for state and path indices, and $c(2{,}852{+}16T_{\mathrm{ctx}}){+}12$ for packed-tree pruning buffers and the $16{\times}T_{\mathrm{ctx}}$ 1-byte tree-attention mask, matching all 98 runtime allocations (${\sim}4$~MiB/request at $T_{\mathrm{ctx}}{=}262{,}144$).

\par\medskip\noindent\begin{minipage}{\linewidth}
\centering
\captionof{table}{Recurrent verification payload per request per GPU (excluding metadata; $1\text{ MiB}=2^{20}$ bytes). \textbf{(a)}~Qwen3.8-27B ($\mathrm{TP}{=}2, W{=}16$) component and ablation breakdown. \textbf{(b)}~Cross-architecture payload across target configurations ($^*$Kimi-Linear-48B-A3B at $\mathrm{TP}{=}1$ is an analytical single-GPU estimate).}
\label{tab:byte_ledger}
\vspace{4pt}
\begin{minipage}[t]{0.475\linewidth}
\centering
{\scriptsize\textbf{(a) Qwen3.8-27B ($\mathrm{TP}{=}2, W{=}16$) breakdown}\par\vspace{2pt}}
\scriptsize\renewcommand{\arraystretch}{0.95}
\setlength{\tabcolsep}{3.0pt}
\begin{tabular}[t]{@{}lrr@{}}
\toprule
Component & Bytes & MiB \\
\midrule
Static state ($48\cdot 16\cdot 24\cdot 128^2\cdot 4$) & 1,207,959,552 & 1,152.00 \\
Static conv.\ ($48\cdot 16\cdot 5{,}120\cdot 3\cdot 2$) & 23,592,960 & 22.50 \\
\textbf{Static-16 total} & \textbf{1,231,552,512} & \textbf{1,174.50} \\
\midrule
Three slots per layer, state only & 226,492,416 & 216.00 \\
Shared 16-slot buffer plus replay & 40,968,192 & 39.07 \\
\midrule
Shared stack ($3\cdot 24\cdot 128^2\cdot 4$) & 4,718,592 & 4.50 \\
QKV replay ($48\cdot 16\cdot 2\cdot 5{,}120\cdot 2$) & 15,728,640 & 15.00 \\
Gate replay ($48\cdot 16\cdot 2\cdot 24\cdot 2$) & 73,728 & 0.07 \\
\textbf{\TreeStack{} total} & \textbf{20,520,960} & \textbf{19.57} \\
\bottomrule
\end{tabular}
\end{minipage}\hfill
\begin{minipage}[t]{0.505\linewidth}
\centering
{\scriptsize\textbf{(b) Cross-architecture payload (bytes)}\par\vspace{2pt}}
\scriptsize\renewcommand{\arraystretch}{0.95}
\setlength{\tabcolsep}{2.6pt}
\begin{tabular}[t]{@{}lcrrr@{}}
\toprule
Model & TP, $W$ & Static & \TreeStack{} & Ratio \\
\midrule
Qwen3.8-27B & 2, 16 & 1,231,552,512 & 20,520,960 & $60.0\times$ \\
Qwen3.6-35B-A3B & 2, 16 & 515,112,960 & 11,040,768 & $46.7\times$ \\
Kimi-Linear-48B-A3B & 2, 16 & 347,340,800 & 12,331,008 & $28.2\times$ \\
Kimi-Linear-48B-A3B$^*$ & 1, 16 & 694,681,600 & 24,662,016 & $28.2\times$ \\
Nemotron-3-Super-120B-FP8 & 2, 16 & 1,361,838,080 & 19,480,576 & $69.9\times$ \\
Nemotron-3-Super-120B-FP8 & 2, 8 & 680,919,040 & 10,788,864 & $63.1\times$ \\
\bottomrule
\end{tabular}
\end{minipage}
\end{minipage}\par\medskip

\noindent\textbf{Payload breakdown.}
On Qwen3.8-27B ($\mathrm{TP}{=}2, W{=}16$; Table~\ref{tab:byte_ledger}a), Static-16 uses $1{,}174.50$~MiB per request ($1{,}152.00$~MiB of 2D recurrent state plus $22.50$~MiB of convolution snapshots). Without cross-layer sharing, \ErshovLast{} alone (three slots per layer, \S\ref{sec:ershov}) cuts 2D state by $5.33\times$ ($1{,}152.00{\to}216.00$~MiB). Sharing a 16-slot buffer across all 48 layers with 1D replay lowers total payload to $39.07$~MiB, and combining cross-layer sharing with \ErshovLast{} (three slots) halves it to $19.57$~MiB---a $60.0\times$ reduction below Static-16 that saves $624$~MiB/GPU over the shared 16-slot layout at capacity $c{=}32$. Across all six target configurations in Table~\ref{tab:byte_ledger}b, \TreeStack{} cuts per-request payload by $28.2\times$--$69.9\times$.

\noindent\textbf{Startup KV capacity.}
Freed recurrent workspace directly expands the startup KV-cache pool (Table~\ref{tab:startup_kv}). On long-context Qwen3.8-27B runs ($C{=}32$), Static-16 leaves only $35.6\text{K}$--$42.1\text{K}$ KV tokens (vs.\ $971.8\text{K}$--$1.18\text{M}$ for \TreeStack{}-16, $23.1\times$--$33.3\times$), fitting only a few active requests at once while queuing the rest; \TreeStack{}-16 cuts GovReport median TTFT from $30.0$--$43.4$~s to $2.4$--$3.3$~s (Figure~\ref{fig:serving_summary}b). \TreeStack{} also enables minimum-GPU deployments where Static-Tree fails to start with OOM: single-GPU Qwen3.8-27B ($\mathrm{TP}{=}1$) reaches $692.1$ and $884.1$~tok/s on MultiNews at $C{=}8$ and $16$; 2-GPU Nemotron-3 ($\mathrm{TP}{=}2$, Table~\ref{tab:e2e_serving}) fits $1{,}388{,}038$ KV tokens; and Kimi-Linear ($\mathrm{TP}{=}2$) under a $57.5$~GiB per-GPU memory cap (emulating a single-GPU budget) fits $282{,}325$ KV tokens and reaches $847.8$~tok/s at $C{=}32$.

\par\medskip\noindent\begin{minipage}{\linewidth}
\centering
\captionof{table}{Startup KV-cache capacity (tokens) across standard-TP target--drafter pairs ($C_{\max}{=}32$).}
\label{tab:startup_kv}
\vspace{3pt}
\scriptsize\renewcommand{\arraystretch}{0.95}
\setlength{\tabcolsep}{7pt}
\begin{tabular}{@{}llcrrr@{}}
\toprule
Model & Drafter & TP, $W$ & Static & \TreeStack{} & Gain \\
\midrule
Qwen3.8-27B & DFlash-2 & 2, 16 & 42,105 & 971,805 & $23.1\times$ \\
            & MTP      & 2, 16 & 35,568 & 1,184,021 & $33.3\times$ \\
Qwen3.6-35B-A3B & DFlash-2 & 2, 16 & 924,087 & 1,662,963 & $1.80\times$ \\
                & MTP      & 2, 16 & 1.76M & 3.24M & $1.84\times$ \\
                & EAGLE-3  & 2, 16 & 1.81M & 3.29M & $1.81\times$ \\
Kimi-Linear-48B-A3B & DFlash & 2, 16 & 359,491 & 714,851 & $1.99\times$ \\
Nemotron-3-Super-120B-FP8 & DFlash & 4, 8 & 5.95M & 8.35M & $1.40\times$ \\
\bottomrule
\end{tabular}
\end{minipage}\par\medskip

\subsection{Cross-Request Budget Allocation and Serving}
\label{app:lextopk}

\noindent\textbf{Sustained streams.}
At $C{=}32$, three 256-request streams build on the 64-prompt subsets: (i)~OPB ($\times 4$); (ii)~1:1 mix (64 HumanEval + 64 MATH-500 + 64 OPB $\times 2$); and (iii)~Four-dataset mix (64 each of HumanEval, MATH-500, OPB, MultiNews). At $\bar m{=}8$, $(8,4)$ and $(8,1)$ shared the same Uniform-8 passes paired 1-to-1. Separately, 10 untimed trace runs verified exact budget adherence over $116{,}909$ request-steps.

\noindent\textbf{Allocation by task.}
On the $1{:}1$ mix, \LexTopK{} used a mean budget of eight nodes per request and a floor of four (Table~\ref{tab:task_allocation}). On both models, OPB averaged fewer than eight nodes per active request-step, while HumanEval and MATH-500 each averaged more than eight.

\par\medskip\noindent\begin{minipage}{\linewidth}
\centering
\captionof{table}{Mean allocated nodes per active request-step on the $1{:}1$ mix under \LexTopK{} $(\bar m,m_{\min})=(8,4)$ (vs.\ uniform $8.00$ across all tasks; untimed traces).}
\label{tab:task_allocation}
\vspace{3pt}
\scriptsize\renewcommand{\arraystretch}{0.95}
\setlength{\tabcolsep}{6pt}
\begin{tabular}{@{}lrrr@{}}
\toprule
Model & OPB & HumanEval & MATH-500 \\
\midrule
Qwen3.8-27B & 6.56 & 13.08 & 9.90 \\
Qwen3.6-35B-A3B & 6.60 & 12.24 & 10.16 \\
Uniform $(8,8)$ & 8.00 & 8.00 & 8.00 \\
\bottomrule
\end{tabular}
\end{minipage}\par\medskip

\noindent\textbf{Serving throughput.}
In a separate paired comparison with Uniform-8 on 64 OPB requests at $C{=}32$, \LexTopK{} $(8,4)$ raised mean accepted length over Uniform-8 by $9.5\%$ on 27B ($4.33{\to}4.74$) and $7.5\%$ on 35B ($3.74{\to}4.02$), lifting batch throughput by $+10.1\%$ on 27B ($2{,}897.1$ vs.\ $2{,}632.3$~tok/s) and $+1.6\%$ on 35B ($3{,}504.8$ vs.\ $3{,}450.9$~tok/s). On 256-request OPB streams, $(8,4)$ ratios are $1.032\times$ on 27B and $1.035\times$ on 35B (Table~\ref{tab:h16_lextopk}). Across all 18 equal-budget comparisons in Table~\ref{tab:h16_lextopk}, \LexTopK{} wins $17/18$ ($12/12$ with $m_{\min}{\ge}2$; sole near-tie $0.997\times$ on 35B OPB $(8,1)$), lifting batch throughput by $+0.4\%$--$+13.0\%$ and active per-request throughput by $+9.8\%$--$+41.2\%$. Against unpruned $W{=}16$ trees on the $1{:}1$ mix ($3{,}728.8$~tok/s on 27B; $4{,}534.0$~tok/s on 35B), \LexTopK{} wins all $6/6$ configurations by $+0.4\%$--$+9.0\%$ (up to $+9.0\%$ on 27B $(8,4)$ and $+7.8\%$ on 35B $(8,1)$, $+7.0\%$ at $(6,2)$).

\noindent\textbf{Tail performance.}
Across all 18 comparisons (Table~\ref{tab:h16_lextopk}), 95th-percentile time per output token (TPOT) ratios span $0.859\times$--$1.283\times$ ($<1$: lower tail latency); at $\bar m{=}8$, raising $m_{\min}$ $1{\to}4$ lowered P95 TPOT in $4/6$ settings.

\par\medskip\noindent\begin{minipage}{\linewidth}
\centering
\captionof{table}{Qwen DFlash-2 ($\mathrm{TP}{=}2,C{=}32$, 256 req/stream). \LexTopK{} $(\bar m,m_{\min})$ vs.\ Uniform $(\bar m,\bar m)$ (tok/s); ratios are \LexTopK{}/Uniform. \textit{Pass Range}: min--max per-pass ratio; \textit{Per req.}: active tok/s; \textit{P95 TPOT}: 95th-pct.\ latency ratio ($\downarrow$ better).}
\label{tab:h16_lextopk}
\vspace{3pt}
\scriptsize\renewcommand{\arraystretch}{0.92}
\setlength{\tabcolsep}{4.5pt}
\begin{tabular}{@{}llcrrrrrrr@{}}
\toprule
Model & Stream & $\bar m,m_{\min}$ & \LexTopK{} & Uniform & Batch & Pass Range & Per req. & AL & P95 TPOT \\
\midrule
\multirow{9}{*}{Qwen3.8-27B}
 & OPB & 8, 4 & 3{,}629.1 & 3{,}516.4 & \textbf{1.032} & $[1.023,1.041]$ & 1.137 & 1.068 & 1.111 \\
 &  & 8, 1 & 3{,}773.6 & 3{,}516.4 & \textbf{1.073} & $[1.060,1.086]$ & 1.127 & 1.083 & 1.125 \\
 &  & 6, 2 & 3{,}591.0 & 3{,}397.2 & \textbf{1.057} & $[1.057,1.057]$ & 1.218 & 1.089 & 1.183 \\
 & 1:1 & 8, 4 & 4{,}066.2 & 3{,}805.3 & \textbf{1.069} & $[1.064,1.073]$ & 1.198 & 1.106 & 1.161 \\
 &  & 8, 1 & 3{,}873.2 & 3{,}805.3 & \textbf{1.018} & $[0.981,1.055]$ & 1.178 & 1.086 & 1.242 \\
 &  & 6, 2 & 3{,}744.0 & 3{,}506.4 & \textbf{1.068} & $[1.058,1.078]$ & 1.334 & 1.119 & 1.245 \\
 & Four & 8, 4 & 3{,}355.7 & 3{,}342.8 & \textbf{1.004} & $[0.988,1.019]$ & 1.204 & 1.087 & 1.234 \\
 &  & 8, 1 & 3{,}407.7 & 3{,}342.8 & \textbf{1.019} & $[1.017,1.022]$ & 1.214 & 1.089 & 1.142 \\
 &  & 6, 2 & 3{,}237.1 & 2{,}889.5 & \textbf{1.120} & $[1.094,1.147]$ & 1.412 & 1.122 & 1.155 \\
\midrule
\multirow{9}{*}{Qwen3.6-35B-A3B}
 & OPB & 8, 4 & 4{,}360.2 & 4{,}214.2 & \textbf{1.035} & $[1.027,1.042]$ & 1.144 & 1.061 & 1.110 \\
 &  & 8, 1 & 4{,}200.1 & 4{,}214.2 & 0.997 & $[0.995,0.998]$ & 1.098 & 1.054 & 1.216 \\
 &  & 6, 2 & 4{,}352.2 & 4{,}210.5 & \textbf{1.034} & $[1.026,1.041]$ & 1.177 & 1.083 & 1.162 \\
 & 1:1 & 8, 4 & 4{,}637.0 & 4{,}481.2 & \textbf{1.035} & $[0.970,1.104]$ & 1.190 & 1.093 & 1.148 \\
 &  & 8, 1 & 4{,}886.3 & 4{,}481.2 & \textbf{1.090} & $[1.059,1.123]$ & 1.220 & 1.093 & 0.865 \\
 &  & 6, 2 & 4{,}853.4 & 4{,}295.6 & \textbf{1.130} & $[1.128,1.132]$ & 1.310 & 1.141 & 1.283 \\
 & Four & 8, 4 & 4{,}573.6 & 4{,}195.6 & \textbf{1.090} & $[1.068,1.113]$ & 1.207 & 1.101 & 0.859 \\
 &  & 8, 1 & 4{,}376.1 & 4{,}195.6 & \textbf{1.043} & $[1.027,1.058]$ & 1.199 & 1.094 & 1.128 \\
 &  & 6, 2 & 4{,}362.1 & 4{,}013.2 & \textbf{1.087} & $[1.073,1.101]$ & 1.343 & 1.117 & 1.109 \\
\bottomrule
\end{tabular}
\end{minipage}\par\medskip

\subsection{Kernel and Fused-Commit Latency}
\label{app:kernels}

Table~\ref{tab:commit_latency} reports commit-only latency (\S\ref{sec:fused_commit}: forward and staging). SGLang's native Static-16 commit copies accepted states and short-convolution windows directly across all layers without replaying recurrence ($0.474$~ms on 27B and $0.223$~ms on 35B in CUDA Graph at $C{=}8,\mathrm{AL}{=}4$); \TreeStack{}'s two-launch cross-layer fused replay matches that latency ($0.480$~ms on 27B and $0.219$~ms on 35B) despite replaying the accepted path. On branching GDN trees ($C{=}1,\mathrm{AL}\in\{1,4\}$), median fused commit took $0.064$--$0.083$~ms (27B) and $0.028$--$0.040$~ms (35B); at $C{=}8,m{=}8$ ($\overline{\mathrm{AL}}{=}5.5$), cross-layer fusion cut commit latency from $1.128{\to}0.521$~ms (27B) and $0.606{\to}0.232$~ms (35B).

\noindent\textbf{Ablation of recurrent state storage.}
We timed verify across all 48 (27B) and 30 (35B) layers on five shapes (typical 16-node DFlash-2, mixed, bushy, 16-node chain, pruned 8-node) and $C{\in}\{1,4,8,16,32\}$ (50 settings, 100-replay AB/BA medians; fixed \ErshovLast{} order, FP32 states, BF16 1D operands). On verify alone, the 3-slot stack ($F{+}L$ transfers/layer) beat \texttt{Shared16-WE} ($n{+}L$) by $1.08$--$2.28\times$ and \texttt{Shared16-RW} ($2n$) by $1.09$--$2.31\times$, reaching $1.85$--$2.28\times$ vs.\ \texttt{Shared16-WE} across all five shapes at $C{=}32$ (typical DFlash-2: $18.59{\to}8.16$~ms [$2.28\times$] 27B, $8.08{\to}3.59$~ms [$2.25\times$] 35B; $1.72$--$2.05\times$ w/ $\mathrm{AL}{=}4$ commit). The maximum absolute difference was $0.0$ for both verification outputs and committed states; per-request payload fell $39.07{\to}19.57$~MiB ($-49.9\%$, 27B) and $23.53{\to}10.53$~MiB ($-55.3\%$, 35B), cutting analytical full-state verify traffic $37.5\%$--$94.1\%$ vs.\ \texttt{Shared16-WE} ($54.5\%$ on typical DFlash-2 at $C{=}32$: $50{,}688{\to}23{,}040$~MiB 27B, $21{,}120{\to}9{,}600$~MiB 35B). This ablation isolates scratch storage, not full D3Tree.

\par\medskip\noindent\begin{minipage}{\linewidth}
\centering
\captionof{table}{Commit-only latency (ms), per-layer launches vs.\ two-launch cross-layer fusion ($\mathrm{AL}$ counts replayed nodes including the root; ``---'' indicates configurations not separately profiled). For $C{=}1$ GDN (CUDA Graph and eager), entries report means across $(m,\mathrm{AL})\in\{(8,2),(16,5)\}$; for $C{=}1$ KDA and Mamba-2, medians across branching trees with $\mathrm{AL}\in\{1,4\}$; for $C{=}8$, medians at $\mathrm{AL}{=}4$ (native cross-layer Static-16 snapshot copy takes $0.474$~ms on 27B and $0.223$~ms on 35B).}
\label{tab:commit_latency}
\vspace{3pt}
\scriptsize\renewcommand{\arraystretch}{0.95}
\setlength{\tabcolsep}{5pt}
\begin{tabular}{@{}lrrrrrr@{}}
\toprule
 & \multicolumn{2}{c}{Graph, $C{=}1$} & \multicolumn{2}{c}{Graph, $C{=}8,\mathrm{AL}{=}4$} & \multicolumn{2}{c}{Eager GDN} \\
\cmidrule(lr){2-3}\cmidrule(lr){4-5}\cmidrule(lr){6-7}
Model or layer & Layer & Fused & Layer & Fused & Layer & Fused \\
\midrule
Qwen3.8-27B & 0.431--0.606 & 0.067--0.087 & --- & 0.480 & 3.51 & 0.089 \\
Qwen3.6-35B-A3B & 0.263--0.375 & 0.036--0.046 & --- & 0.219 & 2.16 & 0.039 \\
KDA (20L) & 0.142--0.238 & 0.022--0.032 & 0.351 & 0.163 & --- & --- \\
Mamba-2 (40L, TP4) & 0.236--0.368 & 0.039--0.050 & 0.568 & 0.274 & --- & --- \\
\bottomrule
\end{tabular}
\end{minipage}\par\medskip

\subsection{End-to-End Decoding Comparisons}
\label{app:e2e_cmp}

\noindent\textbf{Break-even against AR on Kimi-Linear.}
At $C{=}1,W{=}16$, post-TTFT decode break-even on GSM8K was $5.30$ tok/step ($14.26/2.69$, Table~\ref{tab:kimi_break_even}); \TreeStack{} averaged $2.86$ ($57.8\%$ of AR), beating AR only on MATH-500 ($\mathrm{AL}{=}5.39$, $1.014\times$).

\par\medskip\noindent\begin{minipage}{\linewidth}
\centering
\captionof{table}{Kimi-Linear-48B-A3B ($C{=}1,W{=}16$) post-TTFT decode latency: AR ms/tok, \TreeStack{} ms/step, and Table~\ref{tab:e2e_serving} $\times$AR throughput ratio.}
\label{tab:kimi_break_even}
\vspace{3pt}
\scriptsize\renewcommand{\arraystretch}{0.95}
\setlength{\tabcolsep}{6pt}
\begin{tabular}{@{}lrrrr@{}}
\toprule
Task & Tree $\mathrm{AL}$ & AR (ms/tok) & \TreeStack{} (ms/step) & $\times$AR \\
\midrule
HumanEval & 2.83 & 2.75 & 14.36 & 0.556 \\
GSM8K & 2.86 & 2.69 & 14.26 & 0.578 \\
MATH-500 & 5.39 & 2.76 & 14.57 & \textbf{1.014} \\
OPB & 2.18 & 2.73 & 14.25 & 0.425 \\
MultiNews & 1.45 & 2.77 & 14.39 & 0.303 \\
GovReport & 1.46 & 2.86 & 14.29 & 0.325 \\
\bottomrule
\end{tabular}
\end{minipage}\par\medskip

\noindent\textbf{Trees versus chains.}
Across 149 matched comparisons (Figure~\ref{fig:tree_vs_chain}), Qwen \mbox{DFlash-2} trees ($W{=}16$) beat equal-budget 16-node Replay-Chain in $35/36$ 64-prompt cells ($17/18$ on 27B with a $1.00\times$ tie on HumanEval $C{=}8$; $18/18$ on 35B) plus $+13.4\%$ ($1.13\times$) on full 164-prompt 27B HumanEval at $C{=}16$ ($36/37$ total; median $1.25\times$, up to $2.44\times$). With DFlash, trees beat Replay-Chain in $0/18$ ($W{=}16$) and $0/4$ ($W{=}8, C{=}32$) cells on Kimi ($0.49\times$--$0.89\times$) and $0/18$ ($\mathrm{TP}{=}4$) / $0/18$ ($\mathrm{TP}{=}2$) cells on Nemotron-3 ($0.58\times$--$0.93\times$). At 4 MTP/EAGLE-3 steps on Qwen, 16-node trees matched or edged 5-node chains only at $C{=}1$ on 27B MTP long-context tasks ($2/18$, $1.00\times$--$1.03\times$) and beat chains in $0/36$ 35B MTP/EAGLE-3 cells ($0.62\times$--$0.98\times$).

\subsection{Numerical Fidelity and Sampling Checks}
\label{app:fidelity}

\noindent\textbf{Operators.}
Against SGLang's reference, \TreeStack{} had $0.0$ error and zero flips in Qwen Layer-0 probes (Table~\ref{tab:h42_fidelity}: $200$ batches, $4{,}000$ nodes, $248{,}320$ vocab), all $20$ KDA ($200$ probes, $2{,}260$ decisions, both TP slices) and $40$ Mamba-2 layers ($400$ probes, $4{,}480$ decisions, TP slices), plus synthetic gates.

\noindent\textbf{Single-turn greedy decoding.}
At $C{=}1$, \TreeStack{} matched Static-Tree output hashes across all $38/38$ BF16 cells ($4{,}800/4{,}800$ paired requests over two waves: $2{,}496/2{,}496$ parallel DFlash/DFlash-2 and $2{,}304/2{,}304$ serial MTP/EAGLE-3 across Qwen and Kimi, $100\%$), while FP8 Nemotron-3 matched mean $\mathrm{AL}$ within $0.04$ (mean diff $0.016$) across all six tasks.

\noindent\textbf{Stochastic decoding.}
On Qwen, $6{,}144$ prefix tests ($4{,}096$ at $T{>}0$, $20{,}000$ draws each) had zero family $\chi^2$ rejections (max AL diff $0.00144$, 24 conditions). On $96{,}000$ four-token GPU trajectories ($T{\in}\{0.6,1.0\}$), $0/200$ Holm--Bonferroni binned $\chi^2$ tests rejected AR equality ($\alpha{=}0.05$; median total variation $0.0245$), showing no significant deviation across tested bins.

\subsection{Multi-Turn Hybrid Prefix-Caching Evaluation}
\label{app:multiturn}

\noindent\textbf{Protocol.}
Following the two-pass protocol in Appendix~\ref{app:protocol}, we compared AR, Static-16, and \TreeStack{}-16 across two Qwen models and two four-turn interleaved workloads with SGLang hybrid prefix caching~\citep{pan2025marconi} (\texttt{UnifiedRadixCache}, $\mathrm{TP}{=}2$, DFlash-2 at $W{=}16$; Table~\ref{tab:multiturn_radix}) in reversed three-method order---Pass~1: (\TreeStack{}-16, Static-16, AR); Pass~2: (AR, Static-16, \TreeStack{}-16). OPB ($S{=}48$ dialogues/model) uses each dialogue's first four user turns; GovReport ($S{=}32$ shortest documents on 27B; all $S{=}64$ on 35B) pairs each Turn-1 document with three fixed analytical follow-ups (Turns~2--4). For $t{\in}\{2,3,4\}$, each method appends its own Turn $t{-}1$ output token IDs (no retokenization) before the Turn-$t$ user turn in round-robin passes over all $S$ sessions. All three methods shared a $49{,}152$-token context limit, $8{,}192$-token chunked prefill, page size $1$, a $64$-token recurrent state-tracking interval (\texttt{extra\_buffer}), and a $0.90$ static memory fraction. We report the realized aggregate turn-4 working set (user tokens plus generated assistant turns without prefix deduplication: ${\sim}140\text{K}$, ${\sim}304\text{K}$, ${\sim}135\text{K}$, and ${\sim}859\text{K}$ tokens) and compute speedup ratios from unrounded two-pass means. Follow-up cache hit rate (\texttt{Hit}) is token-weighted across Turns~2--4, and startup recurrent workspace (\texttt{WS}) counts $\texttt{Cap}{+}1$ per-request snapshot slots for Static-16 versus $\texttt{Cap}{=}32$ shared 3-slot stack and 1D replay buffers for \TreeStack{}-16.

\noindent\textbf{Multi-turn $C{=}1$ repeatability and parity.}
At $C{=}1$, pass-to-pass outputs matched on $100\%$ of turns ($768/768$) for both AR and \TreeStack{}-16 ($99.7\%$ for Static-16). Between Static-16 and \TreeStack{}-16, outputs matched on $100\%$ of follow-up turns whenever both caches retained the dialogue history ($144/144$ follow-up turns on Qwen3.6-35B-A3B OPB and $64/64$ turns in an 8-session-per-model in-cache control, plus $191/192$ Turn-1 sessions). Output differences arose mainly in the three memory-pressured workloads where Static-16 evicted cached prefixes ($0.0\%$--$6.8\%$ hits) and re-prefilled history while \TreeStack{}-16 reused cached states; once minor numerical differences between cache reuse and re-prefilling alter a single token, subsequent turn prompts also change.

\par\medskip\noindent\begin{minipage}{\linewidth}
\centering
\captionof{table}{Four-turn interleaved Qwen + DFlash-2 serving with SGLang hybrid prefix caching (\texttt{UnifiedRadixCache}, \texttt{extra\_buffer}, $\mathrm{TP}{=}2, W{=}16$). \textbf{(a)}~Startup per-GPU recurrent workspace (\texttt{WS}, $1\text{ MiB}{=}2^{20}$~bytes), KV-cache pool, Mamba state slots, and active request capacity (\texttt{Cap}). \textbf{(b)}~Four-turn serving throughput (tok/s), mean $\mathrm{AL}$, Turns~2--4 token-weighted prefix-cache hit rate (\texttt{Hit}), median \texttt{TTFT}, median end-to-end turn latency (\texttt{E2E}, including queue wait), and speedups over Static-16 and AR.}
\label{tab:multiturn_radix}
\vspace{4pt}
{\scriptsize\textbf{(a) Startup per-GPU recurrent workspace, cache pools, and request capacity}\par\vspace{2pt}}
\scriptsize\renewcommand{\arraystretch}{0.95}
\setlength{\tabcolsep}{6pt}
\begin{tabular}{@{}llrrrr@{}}
\toprule
Model & Method & WS (MiB) & KV Pool (tokens) & Mamba Slots & Cap \\
\midrule
\multirow{3}{*}{Qwen3.8-27B}
 & AR & $0.0$ & $764{,}520$ & $291$ & $32$ \\
 & Static-16 & $7{,}047.0$ & $54{,}292$--$55{,}184$ & $25$--$26$ & $5$ \\
 & \textbf{\TreeStack{}-16} & $\mathbf{626.3}$ & $\mathbf{543{,}722}$--$\mathbf{544{,}614}$ & $\mathbf{271}$--$\mathbf{272}$ & $\mathbf{32}$ \\
\midrule
\multirow{3}{*}{Qwen3.6-35B-A3B}
 & AR & $0.0$ & $2{,}043{,}420$--$2{,}045{,}468$ & $583$ & $32$ \\
 & Static-16 & $16{,}211.3$ & $511{,}950$ & $320$ & $32$ \\
 & \textbf{\TreeStack{}-16} & $\mathbf{337.0}$ & $\mathbf{900{,}699}$ & $\mathbf{565}$ & $\mathbf{32}$ \\
\bottomrule
\end{tabular}
\par\vspace{6pt}
{\scriptsize\textbf{(b) Four-turn serving throughput, follow-up cache hit rate, and turn latency}\par\vspace{2pt}}
\scriptsize\renewcommand{\arraystretch}{0.95}
\setlength{\tabcolsep}{3.4pt}
\begin{tabular}{@{}lclrrrrrrrrrr@{}}
\toprule
 & & & & & \multicolumn{3}{c}{Turns 2--4 Follow-Up} & \multicolumn{3}{c}{vs.\ Static-16 ($\uparrow$)} & \multicolumn{2}{c}{vs.\ AR ($\uparrow$)} \\
\cmidrule(lr){6-8}\cmidrule(lr){9-11}\cmidrule(lr){12-13}
Workload & $C$ & Method & Tok/s & $\mathrm{AL}$ & Hit & TTFT (ms) & E2E (s) & Tok/s & TTFT & E2E & Tok/s & E2E \\
\midrule
\multirow{9}{*}{\shortstack[l]{Qwen3.8-27B\\OPB ($S{=}48$)\\${\sim}140\text{K}$ tok}}
 & \multirow{3}{*}{$1$} & AR & $87.2$ & $1.00$ & $95.8\%$ & $129$ & $4.15$ & $0.33\times$ & $1.13\times$ & $0.32\times$ & $1.00\times$ & $1.00\times$ \\
 &  & Static-16 & $266.5$ & $4.89$ & $0.0\%$ & $145$ & $1.33$ & $1.00\times$ & $1.00\times$ & $1.00\times$ & $3.05\times$ & $3.12\times$ \\
 &  & \textbf{\TreeStack{}-16} & $\mathbf{280.2}$ & $4.81$ & $\mathbf{95.9\%}$ & $\mathbf{137}$ & $\mathbf{1.27}$ & $\mathbf{1.05\times}$ & $\mathbf{1.06\times}$ & $\mathbf{1.05\times}$ & $\mathbf{3.21\times}$ & $\mathbf{3.27\times}$ \\
\cmidrule(lr){2-13}
 & \multirow{3}{*}{$8$} & AR & $507.7$ & $1.00$ & $95.8\%$ & $138$ & $5.17$ & $0.60\times$ & $14.02\times$ & $0.71\times$ & $1.00\times$ & $1.00\times$ \\
 &  & Static-16 & $839.8$ & $4.76$ & $0.0\%$ & $1{,}936$ & $3.69$ & $1.00\times$ & $1.00\times$ & $1.00\times$ & $1.65\times$ & $1.40\times$ \\
 &  & \textbf{\TreeStack{}-16} & $\mathbf{1{,}207.5}$ & $4.80$ & $\mathbf{95.8\%}$ & $\mathbf{160}$ & $\mathbf{1.99}$ & $\mathbf{1.44\times}$ & $\mathbf{12.09\times}$ & $\mathbf{1.85\times}$ & $\mathbf{2.38\times}$ & $\mathbf{2.60\times}$ \\
\cmidrule(lr){2-13}
 & \multirow{3}{*}{$32$} & AR & $1{,}032.2$ & $1.00$ & $95.8\%$ & $300$ & $6.96$ & $1.22\times$ & $43.20\times$ & $2.31\times$ & $1.00\times$ & $1.00\times$ \\
 &  & Static-16 & $845.5$ & $4.82$ & $0.0\%$ & $12{,}978$ & $16.05$ & $1.00\times$ & $1.00\times$ & $1.00\times$ & $0.82\times$ & $0.43\times$ \\
 &  & \textbf{\TreeStack{}-16} & $\mathbf{1{,}986.2}$ & $4.93$ & $\mathbf{95.9\%}$ & $\mathbf{316}$ & $\mathbf{3.70}$ & $\mathbf{2.35\times}$ & $\mathbf{41.12\times}$ & $\mathbf{4.34\times}$ & $\mathbf{1.92\times}$ & $\mathbf{1.88\times}$ \\
\midrule
\multirow{9}{*}{\shortstack[l]{Qwen3.8-27B\\GovReport ($S{=}32$)\\${\sim}304\text{K}$ tok}}
 & \multirow{3}{*}{$1$} & AR & $87.2$ & $1.00$ & $99.1\%$ & $129$ & $9.98$ & $0.34\times$ & $4.20\times$ & $0.32\times$ & $1.00\times$ & $1.00\times$ \\
 &  & Static-16 & $258.4$ & $5.10$ & $0.0\%$ & $542$ & $3.15$ & $1.00\times$ & $1.00\times$ & $1.00\times$ & $2.96\times$ & $3.17\times$ \\
 &  & \textbf{\TreeStack{}-16} & $\mathbf{297.2}$ & $5.10$ & $\mathbf{99.1\%}$ & $\mathbf{138}$ & $\mathbf{2.58}$ & $\mathbf{1.15\times}$ & $\mathbf{3.93\times}$ & $\mathbf{1.22\times}$ & $\mathbf{3.41\times}$ & $\mathbf{3.87\times}$ \\
\cmidrule(lr){2-13}
 & \multirow{3}{*}{$8$} & AR & $522.5$ & $1.00$ & $99.2\%$ & $140$ & $11.60$ & $0.72\times$ & $30.33\times$ & $0.71\times$ & $1.00\times$ & $1.00\times$ \\
 &  & Static-16 & $727.5$ & $5.08$ & $0.0\%$ & $4{,}255$ & $8.21$ & $1.00\times$ & $1.00\times$ & $1.00\times$ & $1.39\times$ & $1.41\times$ \\
 &  & \textbf{\TreeStack{}-16} & $\mathbf{1{,}339.1}$ & $5.10$ & $\mathbf{99.1\%}$ & $\mathbf{162}$ & $\mathbf{4.10}$ & $\mathbf{1.84\times}$ & $\mathbf{26.33\times}$ & $\mathbf{2.00\times}$ & $\mathbf{2.56\times}$ & $\mathbf{2.83\times}$ \\
\cmidrule(lr){2-13}
 & \multirow{3}{*}{$32$} & AR & $1{,}230.6$ & $1.00$ & $99.1\%$ & $326$ & $14.65$ & $1.69\times$ & $51.20\times$ & $1.52\times$ & $1.00\times$ & $1.00\times$ \\
 &  & Static-16 & $726.5$ & $5.08$ & $0.0\%$ & $16{,}706$ & $22.32$ & $1.00\times$ & $1.00\times$ & $1.00\times$ & $0.59\times$ & $0.66\times$ \\
 &  & \textbf{\TreeStack{}-16} & $\mathbf{2{,}121.0}$ & $5.12$ & $\mathbf{99.2\%}$ & $\mathbf{364}$ & $\mathbf{8.79}$ & $\mathbf{2.92\times}$ & $\mathbf{45.95\times}$ & $\mathbf{2.54\times}$ & $\mathbf{1.72\times}$ & $\mathbf{1.67\times}$ \\
\midrule
\multirow{9}{*}{\shortstack[l]{Qwen3.6-35B-A3B\\OPB ($S{=}48$)\\${\sim}135\text{K}$ tok\\(in-cache ctrl.)}}
 & \multirow{3}{*}{$1$} & AR & $287.2$ & $1.00$ & $95.8\%$ & $111$ & $1.22$ & $0.62\times$ & $1.07\times$ & $0.63\times$ & $1.00\times$ & $1.00\times$ \\
 &  & Static-16 & $466.0$ & $4.23$ & $95.8\%$ & $120$ & $0.77$ & $1.00\times$ & $1.00\times$ & $1.00\times$ & $1.62\times$ & $1.58\times$ \\
 &  & \textbf{\TreeStack{}-16} & $\mathbf{485.2}$ & $4.23$ & $\mathbf{95.8\%}$ & $\mathbf{119}$ & $\mathbf{0.73}$ & $\mathbf{1.04\times}$ & $\mathbf{1.00\times}$ & $\mathbf{1.05\times}$ & $\mathbf{1.69\times}$ & $\mathbf{1.67\times}$ \\
\cmidrule(lr){2-13}
 & \multirow{3}{*}{$8$} & AR & $1{,}000.1$ & $1.00$ & $95.7\%$ & $115$ & $2.51$ & $0.73\times$ & $1.21\times$ & $0.75\times$ & $1.00\times$ & $1.00\times$ \\
 &  & Static-16 & $1{,}368.9$ & $4.20$ & $95.8\%$ & $139$ & $1.87$ & $1.00\times$ & $1.00\times$ & $1.00\times$ & $1.37\times$ & $1.34\times$ \\
 &  & \textbf{\TreeStack{}-16} & $\mathbf{1{,}422.7}$ & $4.21$ & $\mathbf{95.8\%}$ & $\mathbf{137}$ & $\mathbf{1.82}$ & $\mathbf{1.04\times}$ & $\mathbf{1.01\times}$ & $\mathbf{1.03\times}$ & $\mathbf{1.42\times}$ & $\mathbf{1.38\times}$ \\
\cmidrule(lr){2-13}
 & \multirow{3}{*}{$32$} & AR & $1{,}787.8$ & $1.00$ & $95.9\%$ & $258$ & $5.52$ & $0.71\times$ & $1.05\times$ & $0.59\times$ & $1.00\times$ & $1.00\times$ \\
 &  & Static-16 & $2{,}511.4$ & $4.26$ & $95.5\%$ & $271$ & $3.23$ & $1.00\times$ & $1.00\times$ & $1.00\times$ & $1.40\times$ & $1.71\times$ \\
 &  & \textbf{\TreeStack{}-16} & $\mathbf{2{,}654.2}$ & $4.26$ & $\mathbf{95.5\%}$ & $\mathbf{270}$ & $\mathbf{2.82}$ & $\mathbf{1.06\times}$ & $\mathbf{1.00\times}$ & $\mathbf{1.15\times}$ & $\mathbf{1.48\times}$ & $\mathbf{1.96\times}$ \\
\midrule
\multirow{9}{*}{\shortstack[l]{Qwen3.6-35B-A3B\\GovReport ($S{=}64$)\\${\sim}859\text{K}$ tok}}
 & \multirow{3}{*}{$1$} & AR & $287.3$ & $1.00$ & $99.4\%$ & $112$ & $3.05$ & $0.62\times$ & $2.20\times$ & $0.57\times$ & $1.00\times$ & $1.00\times$ \\
 &  & Static-16 & $460.3$ & $4.36$ & $1.0\%$ & $246$ & $1.75$ & $1.00\times$ & $1.00\times$ & $1.00\times$ & $1.60\times$ & $1.74\times$ \\
 &  & \textbf{\TreeStack{}-16} & $\mathbf{508.9}$ & $4.36$ & $\mathbf{99.4\%}$ & $\mathbf{119}$ & $\mathbf{1.60}$ & $\mathbf{1.11\times}$ & $\mathbf{2.07\times}$ & $\mathbf{1.09\times}$ & $\mathbf{1.77\times}$ & $\mathbf{1.91\times}$ \\
\cmidrule(lr){2-13}
 & \multirow{3}{*}{$8$} & AR & $1{,}175.2$ & $1.00$ & $99.4\%$ & $118$ & $5.47$ & $0.85\times$ & $2.28\times$ & $0.81\times$ & $1.00\times$ & $1.00\times$ \\
 &  & Static-16 & $1{,}375.4$ & $4.37$ & $0.4\%$ & $269$ & $4.43$ & $1.00\times$ & $1.00\times$ & $1.00\times$ & $1.17\times$ & $1.23\times$ \\
 &  & \textbf{\TreeStack{}-16} & $\mathbf{1{,}751.0}$ & $4.37$ & $\mathbf{99.4\%}$ & $\mathbf{136}$ & $\mathbf{3.60}$ & $\mathbf{1.27\times}$ & $\mathbf{1.98\times}$ & $\mathbf{1.23\times}$ & $\mathbf{1.49\times}$ & $\mathbf{1.52\times}$ \\
\cmidrule(lr){2-13}
 & \multirow{3}{*}{$32$} & AR & $2{,}223.4$ & $1.00$ & $99.4\%$ & $275$ & $10.28$ & $1.12\times$ & $5.13\times$ & $1.14\times$ & $1.00\times$ & $1.00\times$ \\
 &  & Static-16 & $1{,}979.1$ & $4.39$ & $6.8\%$ & $1{,}412$ & $11.68$ & $1.00\times$ & $1.00\times$ & $1.00\times$ & $0.89\times$ & $0.88\times$ \\
 &  & \textbf{\TreeStack{}-16} & $\mathbf{3{,}266.4}$ & $4.36$ & $\mathbf{99.4\%}$ & $\mathbf{297}$ & $\mathbf{6.37}$ & $\mathbf{1.65\times}$ & $\mathbf{4.75\times}$ & $\mathbf{1.83\times}$ & $\mathbf{1.47\times}$ & $\mathbf{1.61\times}$ \\
\bottomrule
\end{tabular}
\end{minipage}